\pdfoutput=1
\documentclass[english]{IEEEtran}
\usepackage[T1]{fontenc}
\usepackage{babel}
\usepackage{array}
\usepackage{booktabs}
\usepackage{multirow}
\usepackage{threeparttable}  %
\usepackage{amsmath}
\usepackage{amssymb}
\usepackage{amsthm}
\usepackage{graphicx}
\usepackage{xcolor}
\usepackage{tikz}
\usepackage[unicode=true,hidelinks]{hyperref}

\newtheorem{theorem}{Theorem}
\newtheorem{proposition}{Proposition}
\newtheorem{lemma}{Lemma}
\newtheorem{corollary}{Corollary}
\theoremstyle{definition}

\theoremstyle{remark}
\newtheorem{remark}{Remark}

\newcommand{\dN}{\mathrm{d}N}
\newcommand{\Pd}{P_{\mathbf{d}}}
\newcommand{\tr}{\mathrm{tr}}
\newcommand{\spearman}{\rho_s}

\begin{document}

\title{Rendering Measures Curvedness: An Exact\\
Spherical-Averaging Identity for Multi-View\\
Normal-Map Structure Tensors}

\author{Jun Li\IEEEauthorrefmark{1}, Han Sun\IEEEauthorrefmark{1}\IEEEauthorrefmark{2} and Christy Jie Liang%
\thanks{J. Li, H. Sun and C. Liang are with the Faculty of Engineering and
Information Technology, University of Technology Sydney, Ultimo NSW 2007,
Australia. \texttt{\{jun.li@, han.sun@student, jie.liang@\}.uts.edu.au}.}}

\maketitle
\begingroup
\renewcommand\thefootnote{\ensuremath{*}}
\footnotetext{J. Li and H. Sun contributed equally to this work.}
\renewcommand\thefootnote{\ensuremath{\dagger}}
\footnotetext{Corresponding author.}
\endgroup

\begin{abstract}
Many 3D vision pipelines compute surface saliency by rendering a shape from many
viewpoints, applying a 2D detector to each image, and aggregating the responses
back onto the surface. The geometric quantity that such an aggregate measures is
usually left implicit. In this work, we study this procedure for the trace of the
structure tensor computed on rendered normal maps. Under orthographic projection
and viewing directions distributed uniformly on $S^2$, we prove that the expected
response at a surface point $q$ equals
$\frac{2}{3}\|\dN_q\|_F^2=\frac{2}{3}(\kappa_1^2+\kappa_2^2)$. This value is a
classical curvature invariant, and it equals $\frac{4}{3}$ times the squared
curvedness.
The same spherical moments give closed forms for the classical Harris response
and for the variance of an estimate from a finite set of views. The expected
Harris response also depends on the Gaussian curvature. The relative variance of
a single view is bounded independently of the shape, so a fixed number of views
reaches a given accuracy on every smooth surface. On analytic surfaces, the
measured constant agrees with the prediction to within $1\%$. We also measure how
the identity changes under non-uniform views, self-occlusion, and image
sampling. Under non-uniform views and self-occlusion,
the aggregate follows the closed form for the views that see each point. The
largest departure comes from image gradients measured per pixel, and a per-pixel
correction removes it. Finally, the finite-view estimate is unbiased, so
networks supervised by such aggregates can be trained on noisy targets from a few
views. We train point-cloud networks on targets from four
random views per shape and draw new views in every epoch. Their rank correlation
with the all-view target is at most $0.04$ lower than that of networks trained on
all $256$ views.
\end{abstract}


\section{Introduction}

\begin{figure*}[t]
\centering
\includegraphics[width=\linewidth]{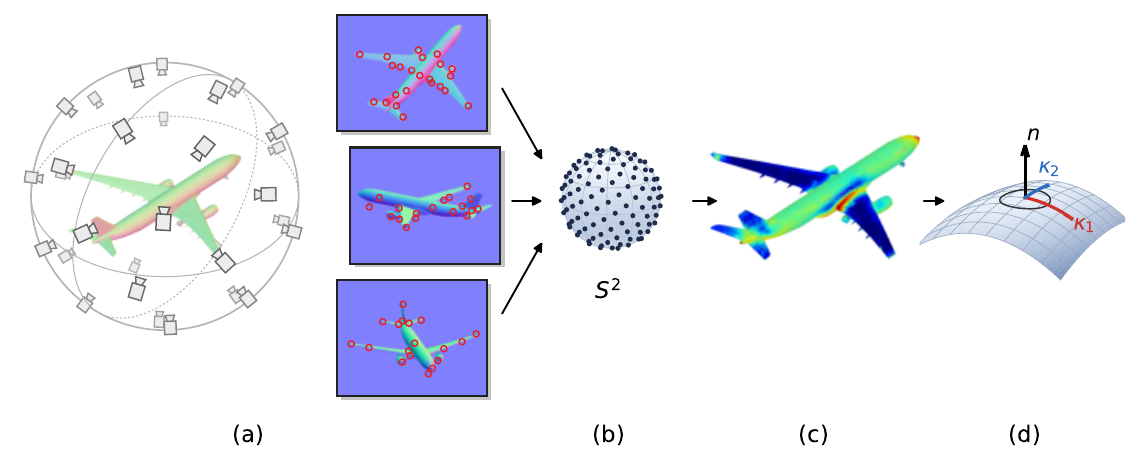}
\caption{Multi-view aggregation of normal-map responses and its limit.
(a) A ShapeNet model is rendered from $L$ viewpoints distributed uniformly on
the sphere. Each view gives a normal
map, shown here in the standard RGB encoding. The trace of the structure tensor
is computed on the two image-plane channels, and red circles mark its local
maxima. (b) The per-pixel responses are back-projected to the visible surface
points and averaged over the viewing directions, which are drawn as dots on
$S^2$. (c) The aggregate $\rho_L$ on the surface, from blue (low) to red (high).
(d) A surface patch with the normal $n$ and the two principal directions, labeled
with their principal curvatures. In the continuous-view limit,
Theorem~\ref{thm:main} shows that the expected aggregate at $q$ equals
$\frac{2}{3}\|\dN_q\|_F^2=\frac{2}{3}(\kappa_1(q)^2+\kappa_2(q)^2)$.}
\label{fig:overview}
\end{figure*}

Many methods obtain 3D features by rendering a 3D shape and applying 2D
operators to the rendered images~\cite{su2015mvcnn,kalogerakis2017,garosi2025cops,zhu2025densematcher}. For saliency
and keypoints, these methods render the shape from many viewpoints and run a 2D
model on each image. The per-pixel outputs are then back-projected to the surface
and accumulated there~\cite{song2021,wimmer2024,gong2025zerokey}
(Figure~\ref{fig:overview}(a--c)). The same route applies to 2D detector
responses such as Harris~\cite{harris1988} or SuperPoint~\cite{detone2018}.
Rendered normal maps are a convenient input for this purpose, because they record
surface orientation independently of texture and lighting. Recent methods feed
rendered normal maps of untextured meshes to an image diffusion
model~\cite{dutt2024} and to Segment Anything~\cite{tang2024samesh,deng2026geosam2}.

The aggregate is easy to compute, but its geometric meaning is usually left
implicit. Each detector response is an image quantity that depends on the
viewpoint, the projection, and the pixel grid. After these responses are
averaged over many views, it is not clear which property of the surface remains.
It is also not clear whether the result depends on the particular set of cameras.
Without an answer, it is hard to say when the aggregate can be trusted, how many
views it needs, and how the choice of 2D response changes it.

In this work, we answer the question for the trace of the structure tensor of a
rendered normal map. This response admits an exact analysis. In the
continuous-view limit under orthographic projection and uniformly distributed
viewing directions, Theorem~\ref{thm:main} shows that the expected response at a
surface point $q$ equals $\frac{2}{3}(\kappa_1(q)^2+\kappa_2(q)^2)$
(Figure~\ref{fig:overview}(d)). This limit is the squared Frobenius norm of the
shape operator, which is a classical invariant. It equals $2C^2$, where $C$ is the
curvedness defined by Koenderink and van Doorn~\cite{koenderink1992}. Our
contribution is to show that the rendering procedure measures this invariant with
an exact constant, and to analyze what follows from this identity.

The identity uses the distribution of views only through its second moment,
which equals $\frac13 I$ for the uniform distribution on $S^2$. For any other set
of cameras, the aggregate at a point follows from the second moment of the views
that see that point. This covers cameras on the upper hemisphere, camera rings
at fixed elevations, and self-occlusion. The fourth moments of the uniform
distribution extend the argument to two further quantities. The classical Harris response
$\det-k\,\tr^2$ has an expected value that depends on the Gaussian curvature $K$
as well as on $\|\dN\|_F^2$, so the choice of 2D response changes the measured
quantity. A finite set of $L$ random views gives an unbiased estimate of the
limit, and its variance decays as $1/L$ with an explicit constant. The relative
variance has an upper bound that does not depend on the shape, so it gives a view
budget for every smooth surface. The unbiased estimate also suggests that networks
supervised by multi-view aggregates can be trained on targets from a few random
views.

Our contributions are summarized as follows:
\begin{itemize}
\item a proof that the continuous-view limit of multi-view normal-map trace
responses equals $\frac{2}{3}\|\dN\|_F^2$, together with the four modeling
assumptions under which it holds. One of these assumptions states how
foreshortening is treated (Sections~\ref{sec:bg} and~\ref{sec:main});
\item closed forms for the aggregate under any distribution of visible views, for
the expected Harris response, and for the variance of the finite-view estimate
(Section~\ref{sec:main});
\item experiments that verify the constant on analytic surfaces to within $1\%$
and relax each assumption in turn (Sections~\ref{subsec:exp1}
and~\ref{subsec:exp2});
\item a test of the shape-independent view budget on analytic surfaces and on
ShapeNet~\cite{chang2015shapenet}. Point-cloud networks trained on targets from four random views that are
redrawn in every epoch reach a rank correlation at most $0.04$ below that of
networks trained on all $256$ views (Section~\ref{subsec:exp3}).
\end{itemize}

\section{Related Work}
\label{sec:related}

\paragraph{Multi-view lifting of 2D models.}
Many methods render a 3D shape from several viewpoints, apply a 2D model to each
image, and fuse the per-view outputs into a shape descriptor or onto the
surface~\cite{wang2013projective,su2015mvcnn,kalogerakis2017}. With 2D foundation
models, this route now gives part
segmentation~\cite{garosi2025cops,tang2024samesh,deng2026geosam2}, dense shape
features and correspondences~\cite{dutt2024,zhu2025densematcher}, and 3D
keypoints~\cite{wimmer2024,gong2025zerokey}. It has also produced mesh saliency
from image saliency~\cite{song2021}. These works evaluate the fused output by its
performance on the downstream task. Our analysis characterizes the quantity that
this route converges to when the 2D response is the trace of the structure tensor
of a normal map.

\paragraph{Curvature invariants.}
Koenderink and van Doorn describe local surface shape with two
quantities~\cite{koenderink1992,koenderink1990}. The shape index encodes the type
of the surface, which ranges over cap, ridge, saddle, rut, and cup. The curvedness
$C=\sqrt{(\kappa_1^2+\kappa_2^2)/2}$ encodes the magnitude of the curvature. The
squared curvedness equals the Casorati curvature
$(\kappa_1^2+\kappa_2^2)/2$~\cite{casorati1890,koenderink2020}. It is also half
the squared Frobenius norm of the shape operator~\cite{docarmo}. This quantity is
therefore classical. Our result concerns the procedure that measures it. We show
that multi-view aggregation of normal-map responses converges to
$\frac{4}{3}C^2$ under the assumptions of Section~\ref{sec:bg}.

\paragraph{Curvature from image structure.}
Several works relate image derivatives to surface curvature. Kunsberg and Zucker
relate the shading flow field of an image to surface curvature through covariant
derivatives, without knowledge of the light source~\cite{kunsberg2014}. They also
extend the occluding contour to closed extremal curves that outline bumps and
dents~\cite{kunsberg2021}.
Recent work shows that the orientation field of a
shaded image predicts the 3D shape that human observers
perceive~\cite{aubuchon2025orientation}. Han and Zickler estimate the logarithm of
the curvedness from shading in each receptive field, and the estimate is stable
under changes of albedo and lighting~\cite{han2024}. These works infer curvature
or shape from a single shaded image. Novatnack and Nishino are closest to our
setting. They parameterize a mesh into a dense normal map and detect corners from
the Gram matrix of its first derivatives~\cite{novatnack2007}. This Gram matrix
is a structure tensor of the normal map. We render normal maps from many views
instead, and ask what the average over views measures. The projection onto each
image plane produces the constant $\frac23$. Assumption A4 excludes the
foreshortening factor, which grows without bound near occluding contours.
Experiment~2 (Section~\ref{subsec:exp2}) measures its effect.

\paragraph{Curvature estimation on meshes and point clouds.}
Direct estimators fit or differentiate the surface in a local neighborhood, for
example with the cotangent Laplacian~\cite{meyer2003}, osculating
jets~\cite{cazals2005}, or corrected curvature
measures~\cite{lachaud2020,lachaud2023}. Their accuracy depends on mesh quality,
noise, and the size of the neighborhood~\cite{gatzke2006,lachaud2023}. Learned
estimators regress normals and curvature from point patches~\cite{guerrero2018} or
learn the weights of a jet fit~\cite{benshabat2020}. The rendering route
differentiates on a regular pixel grid and then averages over views. The
supplementary material (Sec.~S4) compares it with jet fitting at matched
smoothing scales.

\paragraph{3D keypoints and saliency.}
Harris-3D extends the Harris operator to meshes~\cite{sipiran2011}. Learned 3D
keypoint detectors are trained without manual labels on rigid and deformable
shapes~\cite{li2019,you2022,zhong2022,zohaib2024selfgeo,hou2024keygrid}. Mesh
Mamba predicts saliency on textured and non-textured meshes from the mesh
itself~\cite{zhang2025meshmamba}. These methods define salient points by their
own criteria, such as repeatability under rigid transformations or the ability to
reconstruct the shape. A multi-view aggregate of 2D responses gives another
criterion. For the trace response, our analysis shows that this criterion ranks
points by curvedness. Experiment~3 (Section~\ref{subsec:exp3}) uses the aggregate as the training target for
point-cloud networks.

\section{Preliminaries and Problem Setup}
\label{sec:bg}

\subsection{Shape operator and curvedness}

Let $M\subset\mathbb{R}^3$ be a smooth, compact, oriented surface, and let
$N:M\to S^2$ be its unit normal field, which is also called the Gauss map. At a
point $q\in M$, the differential of $N$ is a self-adjoint linear map on the
tangent plane,
\begin{equation}
\dN_q : T_q M \to T_q M,
\qquad
v \mapsto \nabla_v N,
\end{equation}
where $\nabla_v N$ is the derivative of $N$ along the tangent vector $v$. The map
$-\dN_q$ is the shape operator of $M$ at $q$, which is also called the Weingarten
map~\cite{docarmo}. The eigenvalues $\kappa_1(q)\ge\kappa_2(q)$ of $-\dN_q$ are
the principal curvatures of $M$ at $q$, and the corresponding orthonormal
eigenvectors $e_1,e_2\in T_qM$ are the principal directions. The results in this
paper depend only on $\kappa_1^2+\kappa_2^2$ and on $\kappa_1\kappa_2$, so they
do not depend on this sign convention or on the orientation of $M$.

The maps $\dN_q$ and $-\dN_q$ have the same Frobenius norm. In the principal
frame $\{e_1,e_2\}$, $\dN_q=-\mathrm{diag}(\kappa_1,\kappa_2)$, and hence
\begin{equation}
\|\dN_q\|_F^2
=
\kappa_1(q)^2+\kappa_2(q)^2
=
2\,C(q)^2,
\label{eq:dN_F}
\end{equation}
where $C(q)=\sqrt{(\kappa_1^2+\kappa_2^2)/2}$ is the curvedness defined by
Koenderink and van Doorn~\cite{koenderink1992}. The Gaussian curvature is
$K=\kappa_1\kappa_2=\det(\dN_q)$, and it appears in the expected Harris response
of Proposition~\ref{prop:det_form}.

\subsection{Multi-view normal-map aggregation}

A viewing direction $\mathbf d\in S^2$ is a unit vector pointing from the scene
toward the camera. The matrix $\Pd=I_3-\mathbf d\mathbf d^\top$ projects
$\mathbb R^3$ orthogonally onto the image plane $\mathbf d^\perp$, and under
orthographic projection a point $x\in\mathbb R^3$ appears in the image at $\Pd x$.
The normal map rendered from $\mathbf d$ stores at each pixel the unit normal $N$
of the surface point visible at that pixel. We use the two image-plane channels
of this map, which are the coordinates of $\Pd N$ in an orthonormal basis of
$\mathbf d^\perp$. Remark~\ref{rem:channels} treats the third channel
$\langle N,\mathbf d\rangle$.

For an image with $c$ channels, the structure tensor at pixel $u$ is
\begin{equation}
\mathbf S(u)=\sum_{\delta u\in\mathcal W}
\mathbf J(u+\delta u)^\top\mathbf J(u+\delta u)\in\mathbb R^{2\times2},
\label{eq:structure_tensor}
\end{equation}
where $\mathbf J\in\mathbb R^{c\times2}$ is the Jacobian of the image with
respect to the pixel coordinates and $\mathcal W$ is a local window. For $c=1$,
$\mathbf J^\top\mathbf J$ is the outer product of the image gradient with itself.
The classical Harris response~\cite{harris1988} is
\begin{equation}
R(u)=\det\bigl(\mathbf S(u)\bigr)-k\,\bigl[\tr\bigl(\mathbf S(u)\bigr)\bigr]^2,
\label{eq:harris_classical}
\end{equation}
with typically $k\approx0.04$. For the normal map rendered from $\mathbf d$, we
write $\mathbf S_{\mathbf d}(q)$ for the structure tensor at the pixel where $q$
is visible. The analysis takes the limit of a small window, in which
$\mathbf S_{\mathbf d}(q)=\mathbf J^\top\mathbf J$ at that pixel. Our
implementation uses a Gaussian window with a standard deviation of one pixel
(supplementary material, Sec.~S2). We study the trace of this tensor,
\begin{equation}
H_{\mathbf d}(q)
=
\tr\!\bigl(\mathbf S_{\mathbf d}(q)\bigr),
\label{eq:harris_trace}
\end{equation}
which is the sum of the squared lengths of the two columns of $\mathbf J$.
Because $\tr(\mathbf J^\top\mathbf J)=\tr(\mathbf J\mathbf J^\top)$,
Section~\ref{sec:main} computes the trace from the $c\times c$ matrix
$\mathbf J\mathbf J^\top$.

Given views $\{\mathbf d_l\}_{l=1}^{L}\subset S^2$, let $\mathcal V_L(q)$ be the
set of indices $l$ for which $q$ is visible from $\mathbf d_l$. The multi-view
aggregate is the mean response over these views,
\begin{equation}
\rho_L(q)=\frac{1}{|\mathcal V_L(q)|}\sum_{l\in\mathcal V_L(q)} H_{\mathbf d_l}(q).
\label{eq:rho_L}
\end{equation}
In practice, each view is rendered, $H_{\mathbf d_l}$ is computed on the image,
and the result is back-projected to the visible surface points. As
$L\rightarrow\infty$ with views drawn uniformly on $S^2$, $\rho_L(q)$ converges to
the mean of $H_{\mathbf d}(q)$ over the directions from which $q$ is visible.
Section~\ref{sec:main} first analyzes the mean over the whole sphere, written
$\mathbb E_{\mathbf d}[H_{\mathbf d}(q)]$. For a convex surface, the two means
are equal (Remark~\ref{rem:hemisphere}), and
Corollary~\ref{cor:general_views} gives the mean for any other set of visible
directions.

\subsection{Assumptions}
\label{subsec:assumptions}

Theorem~\ref{thm:main} holds under the four assumptions A1 to A4 below.
Experiment~2 (Section~\ref{subsec:exp2}) relaxes each of them.

\begin{enumerate}
\item[A1] \emph{Orthographic projection.} The image is formed by orthographic
projection along $\mathbf d$, so the projection is the same linear map $\Pd$ at
every point of the image. Perspective projection is close to this case when the
camera is far from the object compared with the size of the object.
\item[A2] \emph{Uniform views.} The viewing directions are distributed uniformly
on $S^2$. The trace result uses this distribution only through its second moment
$\frac13 I$, and Corollary~\ref{cor:general_views} replaces it with the second
moment of any other distribution of views.
\item[A3] \emph{Trace response.} The per-view response is the trace
$H_{\mathbf d}$ in~\eqref{eq:harris_trace}, computed on the two image-plane
channels. Proposition~\ref{prop:det_form} treats the determinant and the
classical Harris response, and Remark~\ref{rem:channels} treats the third
channel.
\item[A4] \emph{Surface-length sampling.} The Jacobian $\mathbf J$ is taken
with respect to length on the surface. A pixel grid measures length in the image
plane instead. Along the tangent direction that the projection foreshortens, this
enlarges the gradient by the factor $1/|\langle N(q),\mathbf d\rangle|$, which
grows without bound near the occluding contour. Remark~\ref{rem:surface_length} gives a
per-pixel correction from pixel length to surface length, and our experiments
use it by default.
\end{enumerate}

\section{Main Results}
\label{sec:main}

Section~\ref{subsec:limit} proves the limit identity.
Section~\ref{subsec:views} extends it to other distributions of views.
Section~\ref{subsec:channels} discusses the third channel of the normal map and
the pixel grid, and Section~\ref{subsec:beyond_trace} gives the expected Harris
response and the variance of the finite-view estimate.

\subsection{The limit identity}
\label{subsec:limit}

\begin{theorem}[Limit identity for multi-view normal-map responses]
\label{thm:main}
Let $q\in M$. Under Assumptions A1--A4,
\begin{equation}
\mathbb E_{\mathbf d}[H_{\mathbf d}(q)]
=
\frac23\,\|\dN_q\|_F^2
=
\frac23\bigl(\kappa_1(q)^2+\kappa_2(q)^2\bigr)
=
\frac43\,C(q)^2 .
\label{eq:theorem_statement}
\end{equation}
\end{theorem}

\textit{Proof of Theorem~\ref{thm:main}.} We proceed in three steps. Step~1
writes the response of a single view in terms
of the principal curvatures. Step~2 averages a projected trace over the sphere,
and Step~3 combines the two.

\textit{Step 1 (Response of a single view).} Fix a viewing direction
$\mathbf d$ with $\langle N(q),\mathbf d\rangle\neq0$, so that $q$ does not lie on
the occluding contour. Near $q$, the projection $\Pd$ is then one-to-one on the
surface, and the normal map near the pixel of $q$ is a smooth function of the
surface point. A small displacement of $q$ along a tangent vector $v\in T_qM$
changes the unit normal by $\dN_q(v)$ to first order. The two image-plane
channels store $\Pd N$, and by Assumption A1 the matrix $\Pd$ is the same at every pixel,
so these channels change by $\Pd\,\dN_q(v)$. The remaining
component $\langle\dN_q(v),\mathbf d\rangle\mathbf d$ changes only the third
channel, which Remark~\ref{rem:channels} treats.

By Assumption A4, the Jacobian $\mathbf J$ is taken with respect to length on the surface.
We measure this length in the orthonormal basis $\{e_1,e_2\}$ of principal
directions, where $\dN_q(e_i)=-\kappa_ie_i$. The two columns of $\mathbf J$ are
then $-\kappa_1\Pd e_1$ and $-\kappa_2\Pd e_2$, written in an orthonormal basis
of $\mathbf d^\perp$. The matrix $\Pd$ is symmetric and satisfies $\Pd^2=\Pd$, so
the response of a single view is
\begin{align}
H_{\mathbf d}(q)
&=\tr(\mathbf J^\top\mathbf J)=\tr(\mathbf J\mathbf J^\top)
=\kappa_1^2\|\Pd e_1\|^2+\kappa_2^2\|\Pd e_2\|^2\notag\\
&=\tr\bigl(\Pd\,\mathbf W(q)\,\Pd\bigr),
\label{eq:S_is_PdWPd}
\end{align}
where
\begin{equation}
\mathbf W(q)=\kappa_1^2\,e_1e_1^\top+\kappa_2^2\,e_2e_2^\top
\in\mathbb R^{3\times3}.
\label{eq:gram}
\end{equation}
The matrix $\mathbf W(q)$ lies in the tangent plane, and
$\tr\mathbf W(q)=\kappa_1^2+\kappa_2^2$. This computation uses only the surface
near $q$, so it applies to every direction off the great circle
$\langle N(q),\mathbf d\rangle=0$. This circle has measure zero on $S^2$, and the
expectation in Theorem~\ref{thm:main} is taken over all other directions.

\textit{Step 2 (Spherical average).} The next lemma averages the projected trace
in~\eqref{eq:S_is_PdWPd} over the sphere.

\begin{lemma}[Spherical average of a projected trace]
\label{lem:sph_avg}
Let $A\in\mathbb R^{3\times3}$ be a symmetric matrix and $\mu$ the uniform
probability measure on $S^2$. Then
\begin{equation}
\int_{S^2}\tr\bigl(\Pd A\Pd\bigr)\,\mathrm d\mu(\mathbf d)
=\tfrac23\,\tr(A).
\label{eq:sph_avg}
\end{equation}
\end{lemma}

\begin{proof}
The matrix $\Pd$ is symmetric and idempotent, so for every single view
\begin{equation}
\tr\bigl(\Pd A\Pd\bigr)=\tr(A\Pd)
=\tr(A)-\mathbf d^\top A\mathbf d .
\label{eq:tr_Pd_A_Pd}
\end{equation}
The second moment of the uniform distribution on $S^2$ is
\begin{equation}
\int_{S^2}d_id_j\,\mathrm d\mu(\mathbf d)=\tfrac13\,\delta_{ij}.
\label{eq:second_moment_delta}
\end{equation}
By symmetry, the off-diagonal terms vanish and the three diagonal terms are equal.
The diagonal terms sum to $\int_{S^2}\|\mathbf d\|^2\,\mathrm d\mu=1$, so each of
them equals $\frac13$. Hence
$\int_{S^2}\mathbf d^\top A\mathbf d\,\mathrm d\mu(\mathbf d)=\frac13\tr(A)$, and
integrating~\eqref{eq:tr_Pd_A_Pd} gives $\frac23\tr(A)$.
\end{proof}

\textit{Step 3 (Expected response).} Lemma~\ref{lem:sph_avg} with $A=\mathbf W(q)$
and~\eqref{eq:S_is_PdWPd} give
\begin{equation}
\mathbb E_{\mathbf d}\bigl[H_{\mathbf d}(q)\bigr]
=\tfrac23\,\tr\mathbf W(q)
=\tfrac23\bigl(\kappa_1(q)^2+\kappa_2(q)^2\bigr).
\label{eq:main_equality}
\end{equation}
Equation~\eqref{eq:dN_F} gives the remaining equalities
in~\eqref{eq:theorem_statement}. This completes the proof of
Theorem~\ref{thm:main}. \hfill$\square$

\begin{remark}[The constant is exact]
\label{rem:exact}
In each view, the projection discards the component
$\mathbf d^\top\mathbf W(q)\mathbf d$ of $\tr\mathbf W(q)$ along the viewing
direction. By the second moment~\eqref{eq:second_moment_delta}, this component is
$\frac13\tr\mathbf W(q)$ on average, and the constant $\frac23$ is what remains.
It does not depend on the point $q$, the
shape $M$, or the curvatures. The rank order of
$\mathbb E_{\mathbf d}[H_{\mathbf d}(q)]$ over the surface is therefore the rank
order of curvedness.
\end{remark}

\subsection{Other distributions of views}
\label{subsec:views}

The proof of Lemma~\ref{lem:sph_avg} uses the uniform distribution only in its
last step. Equation~\eqref{eq:tr_Pd_A_Pd} holds for every single view before any
averaging. The aggregate under any other distribution of views therefore follows
from the second moment of the views that see the point.

\begin{corollary}[Arbitrary view distributions]
\label{cor:general_views}
Under Assumptions A1, A3, and A4, let $\mu_q$ be any probability measure on the
directions from which $q$ is visible, and let
$\Sigma_q=\mathbb E_{\mu_q}[\mathbf d\mathbf d^\top]$. Then
\begin{equation}
\mathbb E_{\mu_q}\bigl[H_{\mathbf d}(q)\bigr]
=\tr\mathbf W(q)-\tr\bigl(\Sigma_q\mathbf W(q)\bigr).
\label{eq:general_views}
\end{equation}
\end{corollary}

\begin{proof}
Take the expectation of~\eqref{eq:tr_Pd_A_Pd} with $A=\mathbf W(q)$ under $\mu_q$.
\end{proof}

For the uniform distribution, $\Sigma_q=\frac13 I$, and~\eqref{eq:general_views}
reduces to Theorem~\ref{thm:main}. When the views are drawn independently from a
distribution $\nu$ on $S^2$, $\rho_L(q)$ converges to the left side
of~\eqref{eq:general_views}, where $\mu_q$ is $\nu$ conditioned on the visibility
of $q$. One formula therefore covers cameras on the upper hemisphere, camera
rings at fixed elevations, and self-occlusion. In the principal frame,
\eqref{eq:general_views} becomes
\begin{equation}
\mathbb E_{\mu_q}\bigl[H_{\mathbf d}(q)\bigr]
=\kappa_1^2\bigl(1-e_1^\top\Sigma_qe_1\bigr)
+\kappa_2^2\bigl(1-e_2^\top\Sigma_qe_2\bigr).
\label{eq:general_views_principal}
\end{equation}
The weights $1-e_i^\top\Sigma_qe_i$ depend on how the principal directions are
oriented relative to the cameras. For a non-uniform $\Sigma_q$, points with
equal curvedness can have different aggregates.

\begin{remark}[Visibility]
\label{rem:hemisphere}
For a convex surface, the directions from which $q$ is visible form the
hemisphere $\{\mathbf d:\langle N(q),\mathbf d\rangle>0\}$. The response
$H_{\mathbf d}(q)$ does not change when $\mathbf d$ is replaced by $-\mathbf d$,
because $P_{-\mathbf d}=\Pd$. Its mean over this hemisphere therefore equals its
mean over $S^2$, and Theorem~\ref{thm:main} also holds for the mean over the
visible directions. The same argument applies to
Propositions~\ref{prop:det_form} and~\ref{prop:variance}, whose quantities are
also unchanged under $\mathbf d\mapsto-\mathbf d$. On a non-convex surface,
self-occlusion removes further directions in a way that depends on the point,
and Corollary~\ref{cor:general_views} gives the aggregate for the remaining set.
\end{remark}

\subsection{Third channel and pixel grid}
\label{subsec:channels}

\begin{remark}[Third channel]
\label{rem:channels}
The third channel $\langle N,\mathbf d\rangle$ of the normal map records the
depth component $\langle\dN_q(v),\mathbf d\rangle\mathbf d$ of Step~1. If this
channel also enters the structure tensor, the columns of $\mathbf J$ are
$\dN_q(e_1)$ and $\dN_q(e_2)$, written in an orthonormal basis of
$\mathbb R^3$. Under Assumption A4, the response of a single view is then
$H_{\mathbf d}(q)=\tr\mathbf W(q)=\|\dN_q\|_F^2$ for every direction that sees
$q$, and the factor $\frac23$ becomes $1$. The factor $\frac23$ is therefore the
cost of keeping only the image-plane channels, as Remark~\ref{rem:exact} explains.
Experiment~2 (Section~\ref{subsec:exp2}) measures this setting.
\end{remark}

\begin{remark}[Surface-length correction]
\label{rem:surface_length}
A pixel grid measures gradients per unit length in the image, which violates
Assumption A4. This violation can be undone at each pixel. Let $\mathbf T$ be the
$2\times2$ structure tensor of pixel-length gradients, and let $\mathbf n_2$ be
the image-plane part of the rendered unit normal. Then
$\tr\bigl((I-\mathbf n_2\mathbf n_2^\top)\mathbf T\bigr)$ and
$(1-\|\mathbf n_2\|^2)\det\mathbf T$ are the trace and the determinant per unit
surface length (supplementary material, Sec.~S1-D). Experiment~2 (Section~\ref{subsec:exp2}) measures the
effect of omitting this correction.
\end{remark}

\subsection{Beyond the trace}
\label{subsec:beyond_trace}

Two further closed forms follow from the fourth moments of the uniform
distribution on $S^2$,
\begin{equation}
\int_{S^2}d_id_jd_kd_l\,\mathrm d\mu(\mathbf d)
=\tfrac{1}{15}\bigl(\delta_{ij}\delta_{kl}+\delta_{ik}\delta_{jl}+\delta_{il}\delta_{jk}\bigr).
\label{eq:fourth_moment}
\end{equation}

\begin{proposition}[Classical Harris response]
\label{prop:det_form}
Under Assumptions A1, A2, and A4, let
$R_{\mathbf d}(q)=\det\mathbf S_{\mathbf d}(q)-k\,[\tr\mathbf S_{\mathbf d}(q)]^2$
be the classical Harris response~\eqref{eq:harris_classical} of the two
image-plane channels. Then, for every $\mathbf d$,
\begin{equation}
\det\mathbf S_{\mathbf d}(q)=K(q)^2\langle N(q),\mathbf d\rangle^2,
\label{eq:det_pointwise}
\end{equation}
and
\begin{equation}
\mathbb E_{\mathbf d}\bigl[R_{\mathbf d}(q)\bigr]
=\Bigl(\frac13+\frac{4k}{15}\Bigr)K(q)^2-\frac{8k}{15}\,\|\dN_q\|_F^4 .
\label{eq:det_form}
\end{equation}
\end{proposition}

\begin{proof}
Write $a=\Pd e_1$ and $b=\Pd e_2$. By Step~1, the columns of $\mathbf J$ are
$-\kappa_1a$ and $-\kappa_2b$, so
\begin{align*}
\det\mathbf S_{\mathbf d}
&=\det(\mathbf J^\top\mathbf J)
=\kappa_1^2\kappa_2^2\bigl(\|a\|^2\|b\|^2-\langle a,b\rangle^2\bigr)\\
&=K^2\|a\times b\|^2 .
\end{align*}
Both $a$ and $b$ lie in $\mathbf d^\perp$, so $a\times b$ is parallel to
$\mathbf d$. With $x=\langle e_1,\mathbf d\rangle$ and
$y=\langle e_2,\mathbf d\rangle$, expanding
$a\times b=(e_1-x\mathbf d)\times(e_2-y\mathbf d)$ gives
$\langle a\times b,\mathbf d\rangle=\langle e_1\times e_2,\mathbf d\rangle
=\pm\langle N,\mathbf d\rangle$. Hence
$\det\mathbf S_{\mathbf d}=K^2\langle N,\mathbf d\rangle^2$, and its mean over
$S^2$ is $K^2/3$. For the trace term,
$\tr\mathbf S_{\mathbf d}=\kappa_1^2(1-x^2)+\kappa_2^2(1-y^2)$.
By~\eqref{eq:fourth_moment}, $\mathbb E[x^2]=\frac13$, $\mathbb E[x^4]=\frac15$,
and $\mathbb E[x^2y^2]=\frac1{15}$, so
$\mathbb E[(\tr\mathbf S_{\mathbf d})^2]
=\frac{1}{15}\bigl(8\|\dN_q\|_F^4-4K^2\bigr)$ (supplementary material,
Sec.~S1-B). Combining the two terms gives~\eqref{eq:det_form}.
\end{proof}

The trace response depends only on curvedness. The determinant term depends only
on $K^2$, and it vanishes where $K=0$, for example on a cylinder. The classical
Harris response therefore ranks points by a mixture of curvedness and Gaussian
curvature. Where $K=0$, its expected value is $-\frac{8k}{15}\|\dN_q\|_F^4$,
which is negative.

\begin{proposition}[Finite-view estimate]
\label{prop:variance}
Under Assumptions A1, A3, and A4, let $\mathbf d_1,\dots,\mathbf d_L$ be drawn
independently from the uniform distribution on $S^2$ or on the hemisphere
$\{\mathbf d:\langle N(q),\mathbf d\rangle>0\}$. Then the mean
$\frac1L\sum_{l=1}^{L}H_{\mathbf d_l}(q)$ is an unbiased estimate of
$\frac23\|\dN_q\|_F^2$, with variance
\begin{equation}
\frac{4}{45\,L}\Bigl(\|\dN_q\|_F^4-3K(q)^2\Bigr).
\label{eq:variance}
\end{equation}
\end{proposition}

\begin{proof}
Theorem~\ref{thm:main} and Remark~\ref{rem:hemisphere} give the mean. From the
proof of Proposition~\ref{prop:det_form},
\begin{align*}
\mathrm{Var}[H_{\mathbf d}]&=\tfrac{1}{15}\bigl(8\|\dN_q\|_F^4-4K^2\bigr)
-\tfrac49\|\dN_q\|_F^4\\
&=\tfrac{4}{45}\bigl(\|\dN_q\|_F^4-3K^2\bigr).
\end{align*}
This value is the same on the hemisphere, because $H_{\mathbf d}$ does not change
under $\mathbf d\mapsto-\mathbf d$. Independent views divide the variance by $L$.
\end{proof}

On a convex surface with views drawn uniformly on $S^2$, the views that see $q$
are uniform on this hemisphere. The aggregate $\rho_L(q)$ in~\eqref{eq:rho_L} is
then such a mean, with $L$ replaced by the number $|\mathcal V_L(q)|$ of views
that see $q$.

Dividing the variance of a single view by its squared mean gives the relative
variance
\begin{equation}
\frac{\mathrm{Var}[H_{\mathbf d}(q)]}{\mathbb E[H_{\mathbf d}(q)]^2}
=\frac15\Bigl(1-\frac{3K(q)^2}{\|\dN_q\|_F^4}\Bigr)\in\Bigl[\frac1{20},\frac15\Bigr].
\label{eq:relvar}
\end{equation}
It depends only on the ratio of the principal curvatures. Because
$K^2\le\frac14\|\dN_q\|_F^4$, the relative variance is largest where $K=0$ and
smallest where $|\kappa_1|=|\kappa_2|$, which includes umbilic points. For views
drawn as in Proposition~\ref{prop:variance}, the relative standard error of the
mean of $L$ views is therefore at most $\sqrt{1/(5L)}$ at every point of every
smooth surface. A fixed number of views thus reaches a given accuracy regardless
of the shape. For example, $20$ views give a relative standard error of at most
$10\%$.

We checked~\eqref{eq:det_pointwise}--\eqref{eq:relvar} by Monte Carlo with
$10^6$ directions on the sphere and the hemisphere, for four pairs of principal
curvatures. All values agree with the closed forms within $1\%$.

\section{Experiments}
\label{sec:experiments}

\begin{figure}[t]
  \centering
  \includegraphics[width=0.92\linewidth]{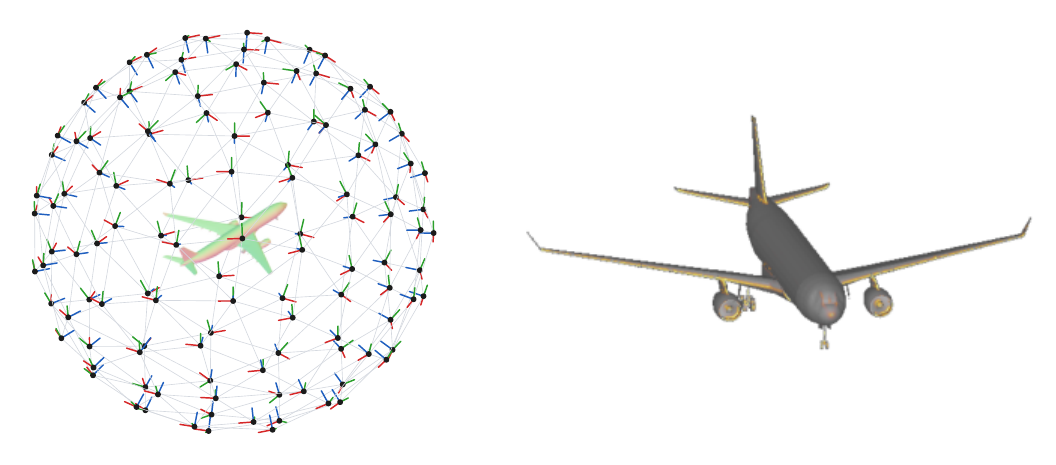}
  \caption{Multi-view normal-map rendering. Left: uniformly distributed cameras.
  Each camera is drawn as its coordinate frame, with the image axes in red and
  green and the optical axis in blue. Right: trace response of one normal-map view,
  overlaid on the shaded model. The normal map is not smoothed before
  differentiation. The responses of all views are back-projected and averaged to
  obtain the per-vertex aggregate $\rho_L$.}
  \label{fig:mv_harris}
\end{figure}

The three experiments follow the structure of the analysis. Experiment~1
verifies the constant on surfaces with known curvature. Experiment~2 relaxes
each assumption. Experiment~3 tests the view budget of
Proposition~\ref{prop:variance} and uses finite-view estimates as training
targets. Figure~\ref{fig:mv_harris} shows the rendering setup that all
experiments share.

\subsection{Experiment 1: The constant on analytic surfaces}
\label{subsec:exp1}

We use four surfaces whose principal curvatures have closed forms. They are a
sphere, an ellipsoid, a superquadric $\sum_i|x_i/s_i|^4=1$, and a torus. Each
surface is defined implicitly, so the normal and $\kappa_1^2+\kappa_2^2$ at every
mesh vertex follow from the analytic gradient and Hessian. No curvature estimate
from the mesh enters the reference. The $L$ viewing directions lie on a Fibonacci
lattice~\cite{gonzalez2010fibonacci}, which covers the sphere nearly uniformly. The renderer follows Assumptions A1,
A3, and A4. It interpolates the analytic normals across each triangle and
does not take finite differences across occluding contours (supplementary
material, Sec.~S2). Views with $\langle N,\mathbf d\rangle<c_0=0.1$ are discarded,
because finite differences are unreliable at grazing angles. The visible
directions of a point on a convex surface then form the cap
$\langle N,\mathbf d\rangle\ge c_0$ instead of a hemisphere. On this cap, the
constant $\frac23$ becomes $\frac12\bigl(1+\frac13(1+c_0+c_0^2)\bigr)=0.685$
(supplementary material, Sec.~S1-A). We report the median ratio
$\rho_L(q)/(\kappa_1(q)^2+\kappa_2(q)^2)$ over vertices, and the rank correlation
$\spearman$ between $\rho_L$ and the analytic curvedness.

\begin{figure*}[t]
\centering
\includegraphics[width=\linewidth]{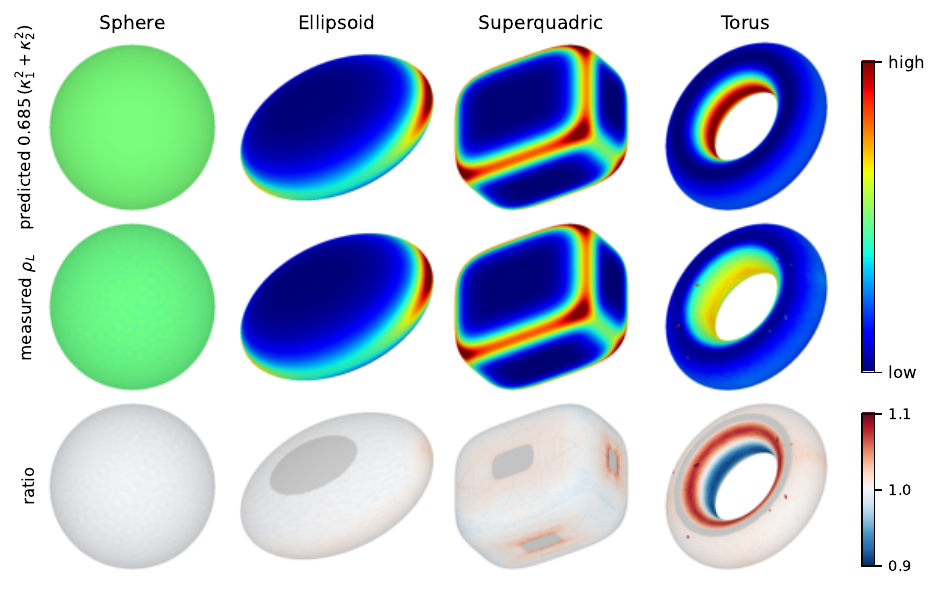}
\caption{Experiment~1 on the four analytic surfaces ($L=800$, $1024$\,px). The
top row is the prediction from the analytic curvature, and the middle row is the
measured aggregate on the same color scale. The bottom row is the ratio of the
two. The flattest $10\%$ of the vertices are gray, because the ratio is unstable
where $\kappa_1^2+\kappa_2^2$ is close to zero. The remaining fine-scale variation
comes from the discretization of the surface, the views, and the image. The
isolated dark points on the torus lie next to occluding contours.}
\label{fig:e1_surfaces}
\end{figure*}

\begin{figure}[t]
\centering
\includegraphics[width=\linewidth]{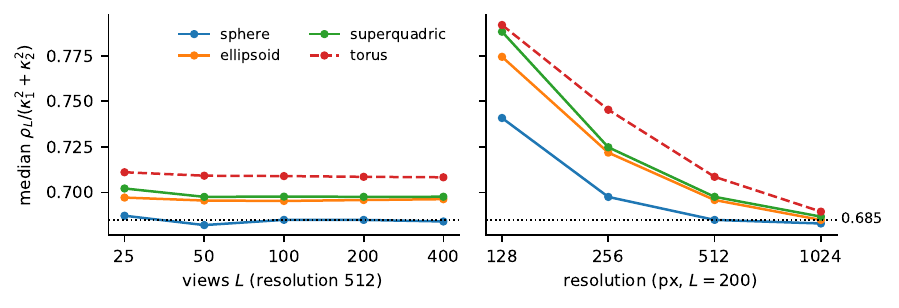}
\caption{Experiment~1. Median ratio between $\rho_L$ and the analytic
$\kappa_1^2+\kappa_2^2$. The ratio barely depends on the number of views, and it
approaches the predicted constant as the resolution grows.}
\label{fig:e1_ratio}
\end{figure}

Figure~\ref{fig:e1_surfaces} compares the prediction and the measured aggregate
vertex by vertex. On the three convex surfaces, the two agree everywhere. On the
torus, the aggregate falls below the prediction on the inner wall that faces the
hole and rises above it on the band just outside. Self-occlusion removes views in
both regions. Figure~\ref{fig:e1_ratio} shows how the median ratio depends on the
number of views and on the image resolution. Between $L=25$ and $L=400$, the
median ratio changes by less than $0.01$ on every surface (supplementary
material, Table~S1). The ratio decreases toward the predicted constant as the
resolution grows, so the remaining bias comes from the pixel grid. The torus stays
slightly above the other surfaces at every resolution. Self-occlusion changes the
visible views of the torus. Corollary~\ref{cor:general_views} accounts for this
change, and the median ratio between the aggregate on the torus and the prediction
of the corollary is $1.003$ (first row of Table~\ref{tab:exp2_assumptions}).
Table~\ref{tab:e1} reports the values at $1024$\,px, where the median ratio lies
between $0.683$ and $0.690$. The rank correlation is $1.000$ on the ellipsoid and
the superquadric and $0.935$ on the torus.

The last column of Table~\ref{tab:e1} uses a simpler renderer. It uses flat face
normals and pixel-length gradients, weights views by their pixel coverage, and
takes finite differences across occluding contours. Together, these
implementation choices lower the rank correlation to $0.844$, $0.929$, and
$0.386$. Experiment~2 measures the effect of pixel-length gradients and of
coverage weighting separately.

\begin{table}[t]
\centering
\caption{Experiment~1: median ratio to $\kappa_1^2+\kappa_2^2$ and rank correlation}
\label{tab:e1}
\small
\begin{threeparttable}
\begin{tabular}{lccc}
\toprule
Surface & Ratio & $\spearman$ & $\spearman$, flat normals \\
\midrule
Sphere       & 0.683 & --    & --    \\
Ellipsoid    & 0.685 & \textbf{1.000} & 0.844 \\
Superquadric & 0.687 & \textbf{1.000} & 0.929 \\
Torus        & 0.690 & \textbf{0.935} & 0.386 \\
\bottomrule
\end{tabular}
\begin{tablenotes}[para,flushleft]\footnotesize
\item[]\hspace{-\labelsep}$L=200$ views. The ratio is measured at $1024$\,px, and its predicted value
is $0.685$. The rank correlation is measured at $512$\,px and is undefined on the
sphere, where curvedness is constant. The last column uses flat face normals,
pixel-length gradients, and area-weighted views, and does not mask occluding
contours.
\end{tablenotes}
\end{threeparttable}
\end{table}

\subsection{Experiment 2: Relaxing the assumptions}
\label{subsec:exp2}

\begin{table}[t]
\centering
\caption{Experiment~2: median ratio to the prediction of
Corollary~\ref{cor:general_views} and rank correlation with
$\kappa_1^2+\kappa_2^2$}
\label{tab:exp2_assumptions}
\scriptsize
\setlength{\tabcolsep}{3.3pt}
\begin{threeparttable}
\begin{tabular}{llcccccc}
\toprule
& & \multicolumn{3}{c}{Ratio to prediction} & \multicolumn{3}{c}{$\spearman$} \\
\cmidrule(lr){3-5}\cmidrule(lr){6-8}
Setting & Relaxes & E & S & T & E & S & T \\
\midrule
Ideal                      & --  & 1.001 & 1.006 & 1.003 & 1.000 & 1.000 & 0.933 \\
Perspective, $d=3$         & A1  & 1.090 & 1.122 & 1.045 & 1.000 & 1.000 & 0.025 \\
Perspective, $d=1.5$       & A1  & 1.194 & 1.244 & 1.088 & 1.000 & 1.000 & $-0.425$ \\
Upper hemisphere           & A2  & 1.001 & 1.006 & 1.004 & 0.981 & 0.985 & 0.391 \\
Three rings                & A2  & 1.001 & 1.006 & 1.004 & 0.999 & 0.998 & 0.938 \\
One ring at $30^\circ$     & A2  & 1.001 & 1.006 & 1.004 & 0.925 & 0.955 & 0.430 \\
Pixel-length gradients     & A4  & 2.002 & 2.581 & 2.682 & 0.990 & 0.986 & 0.444 \\
Area-weighted views        & Eq.~\eqref{eq:rho_L} & 1.101 & 1.108 & 1.101 & 1.000 & 1.000 & 0.972 \\
Three channels$^\dagger$   & A3  & 1.469 & 1.478 & 1.468 & 1.000 & 1.000 & 0.992 \\
Determinant$^\ddagger$     & A3  & 1.003 & 1.030 & 1.012 & 1.000 & 0.987 & 0.997 \\
Harris, $k=0.04$           & A3  & -- & -- & -- & 0.359 & $-0.208$ & 0.998 \\
SuperPoint$^\S$            & A3  & -- & -- & -- & 0.773 & 0.869 & 0.342 \\
\bottomrule
\end{tabular}
\begin{tablenotes}[para,flushleft]\scriptsize
\item[]\hspace{-\labelsep}E, S, and T denote the ellipsoid, the superquadric, and the torus. Each row
changes one element of the first row, and the column Relaxes names the
assumption or the equation that it changes. The ratios leave out the flattest
$10\%$ of the vertices. The Harris response changes sign and SuperPoint has no
closed-form prediction, so these two rows have no ratio.
\item[$\dagger$] The prediction is the two-channel one, so Remark~\ref{rem:channels}
predicts the ratio $1/0.685=1.460$.
\item[$\ddagger$] Ratio to $K^2N^\top\Sigma_qN$ without the $10\%$ of vertices with
the smallest $K^2$, and rank correlation with $K^2$.
\item[$\S$] $L=100$ views at $512$\,px. The trace response in the same run gives rank
correlations of $1.000$, $1.000$, and $0.915$.
\end{tablenotes}
\end{threeparttable}
\end{table}

\begin{figure}[t]
\centering
\includegraphics[width=\linewidth]{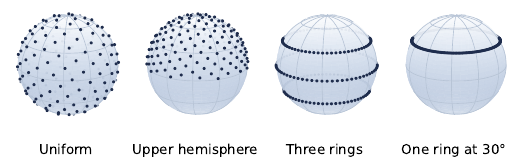}
\caption{Viewing directions of the camera layouts in Experiment~2, with $L=198$
directions in each layout. The uniform layout is a Fibonacci lattice, and the
upper hemisphere keeps the half of a lattice of $2L$ directions above the
equator. Light dots lie on the far side of the sphere.}
\label{fig:e2_layouts}
\end{figure}

Experiment~2 starts from the setting of Experiment~1 and changes one element at
a time. Every setting uses $L=198$ views at $1024$\,px. Perspective projection
relaxes Assumption A1. The camera is at distance $d=3$ or $d=1.5$ from the center
of the object, which is about $7$ or $3$ times the radius of the object. The
field of view is fitted to the object. Camera layouts that occur in practice
relax Assumption A2.
Cameras on the upper hemisphere model an object that rests on a table, so its
underside is never seen. Camera rings model an object that rotates on a turntable
in front of a fixed camera, so the views lie on circles of fixed elevation. We use one ring at
the elevation of $30^\circ$ used by MVCNN~\cite{su2015mvcnn}, and three rings at
$-30^\circ$, $0^\circ$, and $30^\circ$. The number $L=198$ is a multiple of
three, so each of the three rings has $66$ views. Figure~\ref{fig:e2_layouts}
shows these layouts next to the uniform one. Self-occlusion needs no separate setting,
because the torus hides part of its own surface in every view. Three settings
relax Assumption A3. Two replace the trace with the determinant and with the
classical Harris response, and one keeps all three channels of the normal map.
Pixel-length gradients relax Assumption A4 by dropping the per-pixel correction
of Remark~\ref{rem:surface_length}. Finally, we weight each view by the number of pixels that the vertex
covers, which changes the aggregate~\eqref{eq:rho_L} itself. For every setting,
each vertex records the second moment $\Sigma_q$ of the views in which it is
visible. The measured aggregate is then compared with the prediction of
Corollary~\ref{cor:general_views}, or with $K^2N^\top\Sigma_qN$ for the
determinant, which follows from~\eqref{eq:det_pointwise}.

Table~\ref{tab:exp2_assumptions} reports the median ratio and the rank
correlation for each setting. Non-uniform views change the aggregate. With three
rings, the median ratio to the uniform-view constant ranges from
$0.949$ to $1.060$ over the three surfaces (supplementary material, Table~S2).
Corollary~\ref{cor:general_views} accounts for this change. For all three camera
layouts, the median ratio to the prediction of the corollary lies between $1.001$
and $1.006$, and $90\%$ of the vertices lie within $6\%$ of the prediction.
Self-occlusion is present in every row of the torus column. On the torus, the
ratio is $1.003$ for uniform views and $1.004$ for each camera layout, so the
corollary also accounts for self-occlusion. Perspective projection raises the
median ratio to between $1.05$ and $1.12$ at $d=3$, and to between $1.09$ and
$1.24$ at $d=1.5$. A sweep over $d$ on the ellipsoid and the superquadric shows
that this excess decays roughly as $1/d$ (supplementary material, Table~S3). In
all of these settings, the rank correlation on the two convex surfaces stays
above $0.92$. On the torus, the largest value of $\kappa_1^2+\kappa_2^2$ is only
$1.36$ times the smallest, so a factor that varies over the surface by a few
percent can reorder the vertices. With cameras on the upper hemisphere or on a
single ring, $\Sigma_q$ gives such a factor, and the rank correlation on the
torus drops to $0.391$ and $0.430$ even though the aggregate follows the
prediction. Under perspective projection, the excess also varies over the torus,
and the rank correlation drops to $0.025$ at $d=3$ and to $-0.425$ at $d=1.5$.

Pixel-length gradients have the largest effect. They at least double the median
response, and the ratio varies widely across vertices. On each surface, $90\%$ of
the vertices have a ratio between $1.5$ and $5.7$. In a view with $\langle N,\mathbf d\rangle=c$, the
image shortens the surface by the factor $c$ along the image-plane direction of
the normal. The squared pixel-length gradient in this direction is therefore
larger by the factor $1/c^2$. This factor grows without bound as the view
approaches the tangent plane, and only the cutoff $c_0$ limits it. The correction
of Remark~\ref{rem:surface_length} removes this factor at each pixel. Area
weighting raises the response by a nearly constant factor of $1.10$. With three
channels, Remark~\ref{rem:channels} predicts the ratio $1/0.685=1.460$, and the
measured ratio lies between $1.468$ and $1.478$. Both settings leave the ranking
intact. The determinant follows Proposition~\ref{prop:det_form}. Its median
ratio to $K^2N^\top\Sigma_qN$ lies between $1.003$ and $1.030$, and it ranks
vertices by $K^2$. The classical Harris response is negative at $17\%$, $60\%$,
and $56\%$ of the vertices on the three surfaces (supplementary material,
Table~S2). By~\eqref{eq:det_form}, the expected response with $k=0.04$ is
negative wherever $K^2<0.062\,\|\dN\|_F^4$, and this condition holds at $19\%$,
$61\%$, and $62\%$ of the vertices. The Harris response ranks the ellipsoid and
the superquadric poorly by curvedness. On the torus, $\kappa_1$ is constant, so
$K^2$ and $\kappa_1^2+\kappa_2^2$ order the vertices in the same way, and the
Harris response also ranks the torus well. Of the trace, the determinant, and the
Harris response, only the trace has an expected value that depends on curvedness
alone.

The theorem does not cover learned 2D detectors. In a separate run with $L=100$
views at $512$\,px, we aggregate the per-pixel detection scores of
SuperPoint~\cite{detone2018} over the same views and visibility masks as the
trace response. We use the pretrained weights from the authors without
fine-tuning. SuperPoint receives the normal map as the gray image
$\langle N,\mathbf d\rangle=\sqrt{1-n_x^2-n_y^2}$, where $n_x$ and $n_y$ are the
two image-plane channels. This image equals the shading of a Lambertian surface
under a light along the viewing direction, and it does not change when the
camera rotates about its optical axis. The aggregate of SuperPoint correlates
positively with curvedness on all three surfaces, with rank correlations of
$0.773$, $0.869$, and $0.342$ (last row of Table~\ref{tab:exp2_assumptions}). The
trace response in the same run reaches $1.000$, $1.000$, and $0.915$. An RGB
encoding of the normal map gives $0.498$, $0.807$, and $0.424$, which also stay
below the trace (supplementary material, Table~S4). This suggests that
multi-view supervision from SuperPoint on normal maps follows curvedness only in
part.

\subsection{Experiment 3: View budgets and training targets}
\label{subsec:exp3}

\begin{table}[t]
\centering
\caption{Experiment~3: view budget on the analytic surfaces and on ShapeNet}
\label{tab:e4a}
\small
\setlength{\tabcolsep}{2pt}
\begin{threeparttable}
\begin{tabular}{lcc@{\hspace{6pt}}lccc}
\toprule
Surface & Var.\ ratio & $>10\%$ & Category & Rel.\ var. & $>10\%$ & Views \\
\midrule
Ellipsoid    & 0.996 & 0.014 & Airplane & 0.452 & 0.888 & 45 \\
Superquadric & 0.999 & 0.099 & Car      & 0.504 & 0.897 & 50 \\
Torus        & 0.986 & 0.028 & Lamp     & 0.750 & 0.841 & 75 \\
             &       &       & Chair    & 0.795 & 0.929 & 79 \\
             &       &       & Table    & 0.982 & 0.929 & 98 \\
\bottomrule
\end{tabular}
\begin{tablenotes}[para,flushleft]\footnotesize
\item[]\hspace{-\labelsep}The first three columns refer to the analytic surfaces,
and the last four refer to ShapeNet. Var.\ ratio is the median ratio between the
measured and the predicted single-view variance, and $>10\%$ is the fraction of
points whose relative error exceeds $10\%$ with $17$ visible views. On ShapeNet,
Rel.\ var.\ and $>10\%$ use the half of the points with the larger mean response.
Rel.\ var.\ is the median single-view relative variance, and Views is the number
of visible views that gives a relative error of $10\%$. The smooth-surface bound on the relative
variance is $0.174$.
\end{tablenotes}
\end{threeparttable}
\end{table}

\textit{View budget.} Proposition~\ref{prop:variance} bounds the relative
variance of a single view by a constant that does not depend on the shape. With
the grazing cutoff $c_0=0.1$, the bound~\eqref{eq:relvar} becomes $0.174$
(supplementary material, Sec.~S1-C). The relative error of an average over $L$
visible views is therefore at most $\sqrt{0.174/L}$, which is $10.1\%$ for
$L=17$. We test this bound on the analytic surfaces and on
ShapeNet~\cite{chang2015shapenet}. On each
analytic surface, we render $400$ random views and record the single-view
response of $3000$ random vertices. For each vertex, we compare the measured
variance of the single-view response with the variance of
$\tr\mathbf W-\mathbf d^\top\mathbf W\mathbf d$ over the views in which the
vertex is visible. For several budgets $L$, we also draw $L$ visible views $50$
times and measure the root-mean-square relative error of their average with
respect to the average over all visible views. On ShapeNet, we use the $369$
models and the $256$ random views of the training experiment below, with the
preprocessing of the supplementary material (Sec.~S2). The normal map is smoothed
with a Gaussian of standard deviation $s=0.02$ in normalized coordinates before
differentiation. Points with a mean response close to zero make the relative
variance unstable, so we report the median relative variance and the relative
error over the half of the points with the larger mean response.

Table~\ref{tab:e4a} reports the results. On the analytic surfaces, the median
ratio between the measured and the predicted variance lies between $0.986$ and
$0.999$. With $17$ visible views, the relative error exceeds $10\%$ at $1.4\%$,
$9.9\%$, and $2.8\%$ of the vertices, which is consistent with the bound of
$10.1\%$. The superquadric has the largest share of vertices with $K$ close to
zero, where the relative variance approaches the bound. With $35$ visible views, it exceeds $10\%$ at no more than $0.5\%$ of
the vertices (supplementary material, Table~S5). On ShapeNet, the single-view
relative variance is $2.6$ to $5.6$ times the smooth-surface bound. With $17$
visible views, the relative error exceeds $10\%$ at $84\%$ to $93\%$ of the
points. The same rule gives a budget of $45$ to $98$ visible views for a relative
error of $10\%$ (supplementary material, Table~S6). This suggests that creases, thin shells, and
occlusion make the response of a CAD model vary more from view to view than any
smooth surface allows. For such models, the view budget has to come from the
measured relative variance.

\textit{Training targets.} A multi-view aggregate can also serve as the training
target of a network that predicts a per-point saliency from a point cloud. Such a
network gives the saliency of a new shape without rendering it.
Proposition~\ref{prop:variance} has a consequence for this training. With views
drawn at random, $\rho_L$ is an unbiased estimate of the aggregate over all
views. A network trained by regression on unbiased noisy targets approximates
their conditional expectation, which is this aggregate. A network trained on a
new draw of $L$ views per shape in every epoch should therefore come close to one
trained on the aggregate over all views, even for small $L$. A single fixed draw
per shape gives the same noise in every epoch, and the network can fit this
noise. It should therefore do worse at the same $L$. The regression target below
is the logarithm of $\rho_L$, so this argument holds only approximately.

We draw $60$ training and $15$ test models from each of the airplane, car, chair,
lamp, and table categories of ShapeNet. After preprocessing, $294$ training and
$75$ test models remain (supplementary material, Sec.~S2).
For each model, we select $2048$ visible vertices by farthest-point sampling and
store their responses in $256$ random views. A target for any $L$ is then the
average over the visible views in a subset of $L$ views. The reference target
averages all $256$ views. We train two point-cloud networks as regressors. The
first is DGCNN~\cite{wang2019dgcnn} in its part-segmentation configuration, and
the second is PointNet++~\cite{qi2017pointnet2} with single-scale grouping. Both
take the coordinates and normals of the $2048$ points and predict the logarithm
of the target, standardized per shape. Each network is trained for $100$ epochs
with three seeds (supplementary material, Sec.~S2). We compare three kinds of
target. All views uses the reference target. Fixed uses one draw of $L$ views per
shape for the whole training. Redrawn uses a new draw of $L$ views per shape in
every epoch. On the test models, we report the rank correlation $\spearman$
between the prediction and the reference target. We also select $64$ keypoints
from the prediction and report their repeatability under a random rotation about
the vertical axis and Gaussian noise on the coordinates.

Table~\ref{tab:exp4_target} reports the results. With four views drawn anew in
every epoch, the rank correlation is $0.038$ lower than with all $256$ views for
DGCNN and $0.040$ lower for PointNet++. With sixteen redrawn views, the gap
shrinks to $0.013$ and $0.015$. Redrawing the views helps when they are few. At
$L=4$, every seed of Redrawn has a higher rank correlation than every seed of
Fixed. The margin is $0.037$ for PointNet++ and $0.007$ for DGCNN. At $L=16$, the
margin is $0.012$ for PointNet++, and the two kinds of target are within one
standard deviation of each other for DGCNN.
The effect on keypoint repeatability depends on the backbone. For DGCNN, the
repeatability lies between $0.715$ and $0.730$ in all settings. For PointNet++,
redrawing four views gives the highest repeatability. The supplementary material
(Table~S7) repeats the experiment with a reduced DGCNN.

\begin{table}[t]
\centering
\caption{Experiment~3: rank correlation and keypoint repeatability for different training targets}
\label{tab:exp4_target}
\small
\setlength{\tabcolsep}{2pt}
\begin{threeparttable}
\begin{tabular}{llcccc}
\toprule
 & & \multicolumn{2}{c}{DGCNN} & \multicolumn{2}{c}{PointNet++} \\
\cmidrule(lr){3-4}\cmidrule(lr){5-6}
Target & $L$ & $\spearman\uparrow$ & Rep.\ $\uparrow$ & $\spearman\uparrow$ & Rep.\ $\uparrow$ \\
\midrule
All views & 256 & 0.722\,{\scriptsize$\pm$0.003} & 0.715\,{\scriptsize$\pm$0.004} & 0.742\,{\scriptsize$\pm$0.012} & 0.662\,{\scriptsize$\pm$0.008} \\
Fixed & 32 & 0.717\,{\scriptsize$\pm$0.004} & 0.719\,{\scriptsize$\pm$0.007} & 0.729\,{\scriptsize$\pm$0.016} & 0.671\,{\scriptsize$\pm$0.018} \\
Fixed & 16 & 0.710\,{\scriptsize$\pm$0.002} & 0.722\,{\scriptsize$\pm$0.006} & 0.715\,{\scriptsize$\pm$0.005} & 0.675\,{\scriptsize$\pm$0.015} \\
Redrawn & 16 & 0.709\,{\scriptsize$\pm$0.002} & 0.718\,{\scriptsize$\pm$0.007} & \textbf{0.727}\,{\scriptsize$\pm$0.013} & \textbf{0.680}\,{\scriptsize$\pm$0.004} \\
Fixed & 8 & 0.695\,{\scriptsize$\pm$0.003} & 0.729\,{\scriptsize$\pm$0.011} & 0.702\,{\scriptsize$\pm$0.010} & 0.678\,{\scriptsize$\pm$0.008} \\
Redrawn & 8 & \textbf{0.698}\,{\scriptsize$\pm$0.004} & 0.726\,{\scriptsize$\pm$0.003} & \textbf{0.715}\,{\scriptsize$\pm$0.011} & \textbf{0.694}\,{\scriptsize$\pm$0.013} \\
Fixed & 4 & 0.677\,{\scriptsize$\pm$0.003} & 0.727\,{\scriptsize$\pm$0.008} & 0.665\,{\scriptsize$\pm$0.010} & 0.665\,{\scriptsize$\pm$0.007} \\
Redrawn & 4 & \textbf{0.684}\,{\scriptsize$\pm$0.001} & \textbf{0.730}\,{\scriptsize$\pm$0.004} & \textbf{0.702}\,{\scriptsize$\pm$0.011} & \textbf{0.712}\,{\scriptsize$\pm$0.008} \\
\bottomrule
\end{tabular}
\begin{tablenotes}[para,flushleft]\footnotesize
\item[]\hspace{-\labelsep}Mean and standard deviation over three seeds on the
$75$ ShapeNet test models. $L$ is the number of views per shape in each target.
$\spearman$ is the rank correlation between the prediction and the reference
target over all $256$ views, and Rep.\ is the repeatability of $64$ keypoints.
At each $L$, a mean of Redrawn is in bold when it is higher than that of Fixed.
\end{tablenotes}
\end{threeparttable}
\end{table}

\section{Discussion and Limitations}
\label{sec:discussion}

\textit{What the aggregate ranks.} By Theorem~\ref{thm:main}, the aggregate
ranks surface points by $\kappa_1^2+\kappa_2^2$. On a shape with rounded corners
and edges, the aggregate is highest at the corners, where both principal
curvatures are large. Along the edges, one principal curvature is large and the
other is close to zero, and the value is intermediate. Flat regions give values
near zero. The limit depends on the curvedness alone and carries no information
about the shape index. Points with principal curvatures $(\kappa,\kappa)$,
$(\kappa,-\kappa)$, and $(-\kappa,-\kappa)$ have the same limit, and so do points
with $(\kappa,0)$ and $(-\kappa,0)$.
The per-view tensor $\Pd\mathbf W\Pd$ keeps $\kappa_1^2$ and $\kappa_2^2$
separately, so other spherical averages of it can separate points with the same
curvedness. Proposition~\ref{prop:det_form} is one example. The expected Harris
response depends on $K^2$, which separates a cylinder from a sphere with the same
curvedness. The matrix $\mathbf W$ does not depend on the signs of $\kappa_1$ and
$\kappa_2$, and neither does any such average.

\textit{Projection and views.} Corollary~\ref{cor:general_views} makes the view
distribution an explicit input, and Experiment~2 shows that its prediction holds
for non-uniform views and self-occlusion. Theorem~\ref{thm:main} assumes
orthographic projection. Under perspective projection, the excess response
decays roughly as $1/d$ with the camera distance $d$, and the ranking on convex
surfaces is preserved. The orthographic model therefore fits cameras that are far
from the object compared with its size. Pixel-length gradients give the largest
departure from the identity. Near occluding contours, they raise the squared
gradient along the foreshortened direction by the factor $1/c^2$ with
$c=\langle N,\mathbf d\rangle$, and only the cutoff $c_0$ limits this factor. The
per-pixel correction of Remark~\ref{rem:surface_length} removes it.

\textit{Non-smooth surfaces.} Theorem~\ref{thm:main} is stated for smooth
surfaces. On piecewise-linear meshes, $\kappa_1$ and $\kappa_2$ have to be
estimated, either by discrete differential geometry~\cite{meyer2003,cazals2005}
or by finite differences on rendered images. In the second route, the normal map
is smoothed with a Gaussian of width $s$ before differentiation, and the
aggregate then estimates the curvedness at scale $s$. On CAD models, the relative
variance exceeds the smooth-surface bound, and Experiment~3 gives the view budget
from the measured value. On any surface, $\rho_L$ is still an unbiased estimate
of the aggregate over all views. The argument for training on targets from a few
views therefore does not need smoothness.

\section{Conclusion}
\label{sec:conclusion}

In this work, we have proved that the multi-view aggregate of normal-map
structure-tensor traces converges to $\frac23(\kappa_1^2+\kappa_2^2)$ under
orthographic projection and uniformly distributed views. This limit is
$\frac43$ times the squared curvedness. In each view, the projection discards the
component of $\tr\mathbf W$ along the viewing direction, and this component is
one third of $\tr\mathbf W$ on average. For other distributions of visible views,
the second moment of the views gives the aggregate in closed form. The fourth
moments give the expected Harris response and the variance of the finite-view
estimate. On smooth surfaces, a fixed number of views reaches a given accuracy
regardless of the shape. On ShapeNet models, the measured view budget is about
three to six times larger. Point-cloud networks trained on
targets from four random views per epoch come within $0.04$ in rank correlation
of networks trained on all $256$ views.

\bibliographystyle{IEEEtran}
\bibliography{refs}

\begin{thebibliography}{10}
\providecommand{\url}[1]{#1}
\csname url@samestyle\endcsname
\providecommand{\newblock}{\relax}
\providecommand{\bibinfo}[2]{#2}
\providecommand{\BIBentrySTDinterwordspacing}{\spaceskip=0pt\relax}
\providecommand{\BIBentryALTinterwordstretchfactor}{4}
\providecommand{\BIBentryALTinterwordspacing}{\spaceskip=\fontdimen2\font plus
\BIBentryALTinterwordstretchfactor\fontdimen3\font minus
  \fontdimen4\font\relax}
\providecommand{\BIBforeignlanguage}[2]{{%
\expandafter\ifx\csname l@#1\endcsname\relax
\typeout{** WARNING: IEEEtran.bst: No hyphenation pattern has been}%
\typeout{** loaded for the language `#1'. Using the pattern for}%
\typeout{** the default language instead.}%
\else
\language=\csname l@#1\endcsname
\fi
#2}}
\providecommand{\BIBdecl}{\relax}
\BIBdecl

\bibitem{su2015mvcnn}
H.~Su, S.~Maji, E.~Kalogerakis, and E.~Learned-Miller, ``Multi-view
  convolutional neural networks for {3D} shape recognition,'' in
  \emph{Proceedings of the IEEE International Conference on Computer Vision
  (ICCV)}, 2015, pp. 945--953.

\bibitem{kalogerakis2017}
E.~Kalogerakis, M.~Averkiou, S.~Maji, and S.~Chaudhuri, ``{3D} shape
  segmentation with projective convolutional networks,'' in \emph{Proceedings
  of the IEEE Conference on Computer Vision and Pattern Recognition (CVPR)},
  2017, pp. 3779--3788.

\bibitem{garosi2025cops}
M.~Garosi, R.~Tedoldi, D.~Boscaini, M.~Mancini, N.~Sebe, and F.~Poiesi, ``{3D}
  part segmentation via geometric aggregation of {2D} visual features,'' in
  \emph{Proceedings of the IEEE/CVF Winter Conference on Applications of
  Computer Vision (WACV)}, 2025, pp. 3257--3267.

\bibitem{zhu2025densematcher}
J.~Zhu, Y.~Ju, J.~Zhang, M.~Wang, Z.~Yuan, K.~Hu, and H.~Xu, ``{DenseMatcher}:
  Learning {3D} semantic correspondence for category-level manipulation from a
  single demo,'' in \emph{International Conference on Learning Representations
  (ICLR)}, 2025.

\bibitem{song2021}
R.~Song, W.~Zhang, Y.~Zhao, Y.~Liu, and P.~L. Rosin, ``Mesh saliency: An
  independent perceptual measure or a derivative of image saliency?'' in
  \emph{Proceedings of the IEEE/CVF Conference on Computer Vision and Pattern
  Recognition (CVPR)}, 2021, pp. 8849--8858.

\bibitem{wimmer2024}
T.~Wimmer, P.~Wonka, and M.~Ovsjanikov, ``Back to {3D}: Few-shot {3D} keypoint
  detection with back-projected {2D} features,'' in \emph{Proceedings of the
  IEEE/CVF Conference on Computer Vision and Pattern Recognition (CVPR)}, 2024,
  pp. 4154--4164.

\bibitem{gong2025zerokey}
B.~Gong, D.~Gomez, A.~Hamdi, A.~Eldesokey, A.~Abdelreheem, P.~Wonka, and
  M.~Ovsjanikov, ``{ZeroKey}: Point-level reasoning and zero-shot {3D} keypoint
  detection from large language models,'' in \emph{Proceedings of the IEEE/CVF
  International Conference on Computer Vision (ICCV)}, 2025, pp.
  22\,089--22\,099.

\bibitem{harris1988}
C.~Harris and M.~Stephens, ``A combined corner and edge detector,'' in
  \emph{Proceedings of the Alvey Vision Conference}, 1988, pp. 147--151.

\bibitem{detone2018}
D.~DeTone, T.~Malisiewicz, and A.~Rabinovich, ``{SuperPoint}: Self-supervised
  interest point detection and description,'' in \emph{Proceedings of the
  IEEE/CVF Conference on Computer Vision and Pattern Recognition Workshops
  (CVPRW)}, 2018, pp. 337--349.

\bibitem{dutt2024}
N.~S. Dutt, S.~Muralikrishnan, and N.~J. Mitra, ``Diffusion {3D} features
  ({Diff3F}): Decorating untextured shapes with distilled semantic features,''
  in \emph{Proceedings of the IEEE/CVF Conference on Computer Vision and
  Pattern Recognition (CVPR)}, 2024, pp. 4494--4504.

\bibitem{tang2024samesh}
G.~Tang, W.~Zhao, L.~Ford, D.~Benhaim, and P.~Zhang, ``Segment any mesh,''
  arXiv preprint arXiv:2408.13679, 2024.

\bibitem{deng2026geosam2}
K.~Deng, Y.~Yang, J.~Sun, X.~Liu, Y.~Liu, D.~Liang, and Y.-P. Cao, ``{GeoSAM2}:
  Unleashing the power of {SAM2} for {3D} part segmentation,'' in
  \emph{Proceedings of the IEEE/CVF Conference on Computer Vision and Pattern
  Recognition (CVPR)}, 2026.

\bibitem{koenderink1992}
J.~J. Koenderink and A.~J. van Doorn, ``Surface shape and curvature scales,''
  \emph{Image and Vision Computing}, vol.~10, no.~8, pp. 557--564, 1992.

\bibitem{chang2015shapenet}
A.~X. Chang, T.~Funkhouser, L.~Guibas, P.~Hanrahan, Q.~Huang, Z.~Li,
  S.~Savarese, M.~Savva, S.~Song, H.~Su, J.~Xiao, L.~Yi, and F.~Yu,
  ``{ShapeNet}: An information-rich {3D} model repository,'' arXiv preprint
  arXiv:1512.03012, 2015.

\bibitem{wang2013projective}
Y.~Wang, M.~Gong, T.~Wang, D.~Cohen-Or, H.~Zhang, and B.~Chen, ``Projective
  analysis for {3D} shape segmentation,'' \emph{ACM Transactions on Graphics},
  vol.~32, no.~6, 2013.

\bibitem{koenderink1990}
J.~J. Koenderink, \emph{Solid Shape}.\hskip 1em plus 0.5em minus 0.4em\relax
  Cambridge, MA: MIT Press, 1990.

\bibitem{casorati1890}
F.~Casorati, ``Mesure de la courbure des surfaces suivant l'id\'ee commune.
  {S}es rapports avec les mesures de courbure gaussienne et moyenne,''
  \emph{Acta Mathematica}, vol.~14, pp. 95--110, 1890.

\bibitem{koenderink2020}
J.~Koenderink, ``Curvature against the grain,'' \emph{Growth and Form}, vol.~1,
  no.~1, pp. 9--19, 2020.

\bibitem{docarmo}
M.~P. do~Carmo, \emph{Differential Geometry of Curves and Surfaces}.\hskip 1em
  plus 0.5em minus 0.4em\relax Prentice-Hall, 1976.

\bibitem{kunsberg2014}
B.~Kunsberg and S.~W. Zucker, ``How shading constrains surface patches without
  knowledge of light sources,'' \emph{SIAM Journal on Imaging Sciences},
  vol.~7, no.~2, pp. 641--668, 2014.

\bibitem{kunsberg2021}
------, ``From boundaries to bumps: When closed (extremal) contours are
  critical,'' \emph{Journal of Vision}, vol.~21, no.~13, p.~7, 2021.

\bibitem{aubuchon2025orientation}
C.~Aubuchon, R.~Vergne, S.~A. Cholewiak, B.~Kunsberg, D.~Holtmann-Rice, S.~W.
  Zucker, and R.~W. Fleming, ``Orientation fields predict human perception of
  {3D} shape from shading,'' \emph{Proceedings of the National Academy of
  Sciences}, vol. 122, no.~28, p. e2503088122, 2025.

\bibitem{han2024}
X.~Han and T.~Zickler, ``Curvature fields from shading fields,'' in
  \emph{Proceedings of the 2nd NeurIPS Workshop on Symmetry and Geometry in
  Neural Representations}, ser. PMLR, vol. 228, 2024, pp. 232--254.

\bibitem{novatnack2007}
J.~Novatnack and K.~Nishino, ``Scale-dependent {3D} geometric features,'' in
  \emph{Proceedings of the IEEE International Conference on Computer Vision
  (ICCV)}, 2007.

\bibitem{meyer2003}
M.~Meyer, M.~Desbrun, P.~Schr{\"o}der, and A.~H. Barr, ``Discrete
  differential-geometry operators for triangulated 2-manifolds,'' in
  \emph{Visualization and Mathematics III}.\hskip 1em plus 0.5em minus
  0.4em\relax Springer, 2003, pp. 35--57.

\bibitem{cazals2005}
F.~Cazals and M.~Pouget, ``Estimating differential quantities using polynomial
  fitting of osculating jets,'' \emph{Computer Aided Geometric Design},
  vol.~22, no.~2, pp. 121--146, 2005.

\bibitem{lachaud2020}
J.-O. Lachaud, P.~Romon, B.~Thibert, and D.~Coeurjolly, ``Interpolated
  corrected curvature measures for polygonal surfaces,'' \emph{Computer
  Graphics Forum}, vol.~39, no.~5, pp. 41--54, 2020.

\bibitem{lachaud2023}
J.-O. Lachaud, D.~Coeurjolly, C.~Labart, P.~Romon, and B.~Thibert,
  ``Lightweight curvature estimation on point clouds with randomized corrected
  curvature measures,'' \emph{Computer Graphics Forum}, vol.~42, no.~5, 2023.

\bibitem{gatzke2006}
T.~D. Gatzke and C.~M. Grimm, ``Estimating curvature on triangular meshes,''
  \emph{International Journal of Shape Modeling}, vol.~12, no.~1, pp. 1--28,
  2006.

\bibitem{guerrero2018}
P.~Guerrero, Y.~Kleiman, M.~Ovsjanikov, and N.~J. Mitra, ``{PCPNet}: Learning
  local shape properties from raw point clouds,'' \emph{Computer Graphics
  Forum}, vol.~37, no.~2, pp. 75--85, 2018.

\bibitem{benshabat2020}
Y.~Ben-Shabat and S.~Gould, ``{DeepFit}: {3D} surface fitting via neural
  network weighted least squares,'' in \emph{European Conference on Computer
  Vision (ECCV)}, 2020, pp. 20--34.

\bibitem{sipiran2011}
I.~Sipiran and B.~Bustos, ``Harris {3D}: A robust extension of the {H}arris
  operator for interest point detection on {3D} meshes,'' \emph{The Visual
  Computer}, vol.~27, no.~11, pp. 963--976, 2011.

\bibitem{li2019}
J.~Li and G.~H. Lee, ``{USIP}: Unsupervised stable interest point detection
  from {3D} point clouds,'' in \emph{Proceedings of the IEEE/CVF International
  Conference on Computer Vision (ICCV)}, 2019.

\bibitem{you2022}
Y.~You, W.~Liu, Y.~Ze, Y.-L. Li, W.~Wang, and C.~Lu, ``{UKPGAN}: A general
  self-supervised keypoint detector,'' in \emph{Proceedings of the IEEE/CVF
  Conference on Computer Vision and Pattern Recognition (CVPR)}, 2022, pp.
  17\,042--17\,051.

\bibitem{zhong2022}
C.~Zhong, P.~You, X.~Chen, H.~Zhao, F.~Sun, G.~Zhou, X.~Mu, C.~Gan, and
  W.~Huang, ``{SNAKE}: Shape-aware neural {3D} keypoint field,'' in
  \emph{Advances in Neural Information Processing Systems (NeurIPS)}, 2022.

\bibitem{zohaib2024selfgeo}
M.~Zohaib, L.~Cosmo, and A.~Del~Bue, ``{SelfGeo}: Self-supervised and
  geodesic-consistent estimation of keypoints on deformable shapes,'' in
  \emph{European Conference on Computer Vision (ECCV)}, 2024.

\bibitem{hou2024keygrid}
C.~Hou, Z.~Xue, B.~Zhou, J.~Ke, L.~Shao, and H.~Xu, ``{Key-Grid}: Unsupervised
  {3D} keypoints detection using grid heatmap features,'' in \emph{Advances in
  Neural Information Processing Systems (NeurIPS)}, 2024.

\bibitem{zhang2025meshmamba}
K.~Zhang, D.~Zhu, X.~Min, and G.~Zhai, ``Mesh {Mamba}: A unified state space
  model for saliency prediction in non-textured and textured meshes,'' in
  \emph{Proceedings of the IEEE/CVF Conference on Computer Vision and Pattern
  Recognition (CVPR)}, 2025, pp. 16\,219--16\,228.

\bibitem{gonzalez2010fibonacci}
{\'A}.~Gonz{\'a}lez, ``Measurement of areas on a sphere using {Fibonacci} and
  latitude--longitude lattices,'' \emph{Mathematical Geosciences}, vol.~42,
  no.~1, pp. 49--64, 2010.

\bibitem{wang2019dgcnn}
Y.~Wang, Y.~Sun, Z.~Liu, S.~E. Sarma, M.~M. Bronstein, and J.~M. Solomon,
  ``Dynamic graph {CNN} for learning on point clouds,'' \emph{ACM Transactions
  on Graphics}, vol.~38, no.~5, pp. 146:1--146:12, 2019.

\bibitem{qi2017pointnet2}
C.~R. Qi, L.~Yi, H.~Su, and L.~J. Guibas, ``{PointNet++}: Deep hierarchical
  feature learning on point sets in a metric space,'' in \emph{Advances in
  Neural Information Processing Systems (NeurIPS)}, 2017.

\end{thebibliography}


\begin{thebibliography}{10}
\providecommand{\url}[1]{#1}
\csname url@samestyle\endcsname
\providecommand{\newblock}{\relax}
\providecommand{\bibinfo}[2]{#2}
\providecommand{\BIBentrySTDinterwordspacing}{\spaceskip=0pt\relax}
\providecommand{\BIBentryALTinterwordstretchfactor}{4}
\providecommand{\BIBentryALTinterwordspacing}{\spaceskip=\fontdimen2\font plus
\BIBentryALTinterwordstretchfactor\fontdimen3\font minus
  \fontdimen4\font\relax}
\providecommand{\BIBforeignlanguage}[2]{{%
\expandafter\ifx\csname l@#1\endcsname\relax
\typeout{** WARNING: IEEEtran.bst: No hyphenation pattern has been}%
\typeout{** loaded for the language `#1'. Using the pattern for}%
\typeout{** the default language instead.}%
\else
\language=\csname l@#1\endcsname
\fi
#2}}
\providecommand{\BIBdecl}{\relax}
\BIBdecl

\bibitem{ravi2020pytorch3d}
N.~Ravi, J.~Reizenstein, D.~Novotny, T.~Gordon, W.-Y. Lo, J.~Johnson, and
  G.~Gkioxari, ``Accelerating {3D} deep learning with {PyTorch3D},'' arXiv
  preprint arXiv:2007.08501, 2020.

\bibitem{knutsson1993normconv}
H.~Knutsson and C.-F. Westin, ``Normalized and differential convolution,'' in
  \emph{Proceedings of the IEEE Conference on Computer Vision and Pattern
  Recognition (CVPR)}, 1993, pp. 515--523.

\bibitem{yuksel2015poisson}
C.~Yuksel, ``Sample elimination for generating {Poisson} disk sample sets,''
  \emph{Computer Graphics Forum}, vol.~34, no.~2, pp. 25--32, 2015.

\bibitem{zhou2018open3d}
Q.-Y. Zhou, J.~Park, and V.~Koltun, ``{Open3D}: A modern library for {3D} data
  processing,'' arXiv preprint arXiv:1801.09847, 2018.

\bibitem{bernardini1999ballpivot}
F.~Bernardini, J.~Mittleman, H.~Rushmeier, C.~Silva, and G.~Taubin, ``The
  ball-pivoting algorithm for surface reconstruction,'' \emph{IEEE Transactions
  on Visualization and Computer Graphics}, vol.~5, no.~4, pp. 349--359, 1999.

\bibitem{chang2015shapenet}
A.~X. Chang, T.~Funkhouser, L.~Guibas, P.~Hanrahan, Q.~Huang, Z.~Li,
  S.~Savarese, M.~Savva, S.~Song, H.~Su, J.~Xiao, L.~Yi, and F.~Yu,
  ``{ShapeNet}: An information-rich {3D} model repository,'' arXiv preprint
  arXiv:1512.03012, 2015.

\bibitem{detone2018}
D.~DeTone, T.~Malisiewicz, and A.~Rabinovich, ``{SuperPoint}: Self-supervised
  interest point detection and description,'' in \emph{Proceedings of the
  IEEE/CVF Conference on Computer Vision and Pattern Recognition Workshops
  (CVPRW)}, 2018, pp. 337--349.

\bibitem{wang2019dgcnn}
Y.~Wang, Y.~Sun, Z.~Liu, S.~E. Sarma, M.~M. Bronstein, and J.~M. Solomon,
  ``Dynamic graph {CNN} for learning on point clouds,'' \emph{ACM Transactions
  on Graphics}, vol.~38, no.~5, pp. 146:1--146:12, 2019.

\bibitem{qi2017pointnet2}
C.~R. Qi, L.~Yi, H.~Su, and L.~J. Guibas, ``{PointNet++}: Deep hierarchical
  feature learning on point sets in a metric space,'' in \emph{Advances in
  Neural Information Processing Systems (NeurIPS)}, 2017.

\bibitem{dai2017scannet}
A.~Dai, A.~X. Chang, M.~Savva, M.~Halber, T.~Funkhouser, and M.~Nie{\ss}ner,
  ``{ScanNet}: Richly-annotated {3D} reconstructions of indoor scenes,'' in
  \emph{Proceedings of the IEEE Conference on Computer Vision and Pattern
  Recognition (CVPR)}, 2017, pp. 2432--2443.

\bibitem{kingma2015adam}
D.~P. Kingma and J.~Ba, ``Adam: A method for stochastic optimization,'' in
  \emph{International Conference on Learning Representations (ICLR)}, 2015.

\bibitem{loshchilov2017sgdr}
I.~Loshchilov and F.~Hutter, ``{SGDR}: Stochastic gradient descent with warm
  restarts,'' in \emph{International Conference on Learning Representations
  (ICLR)}, 2017.

\bibitem{meyer2003}
M.~Meyer, M.~Desbrun, P.~Schr{\"o}der, and A.~H. Barr, ``Discrete
  differential-geometry operators for triangulated 2-manifolds,'' in
  \emph{Visualization and Mathematics III}.\hskip 1em plus 0.5em minus
  0.4em\relax Springer, 2003, pp. 35--57.

\bibitem{cazals2005}
F.~Cazals and M.~Pouget, ``Estimating differential quantities using polynomial
  fitting of osculating jets,'' \emph{Computer Aided Geometric Design},
  vol.~22, no.~2, pp. 121--146, 2005.

\end{thebibliography}

\end{document}


\title{Supplementary Material for\\
Rendering Measures Curvedness}

\author{Jun Li, Han Sun and Christy Jie Liang}

\maketitle

This document has four parts. Section~\ref{sec:s_deriv} gives the derivations
that the main paper states without proof. Section~\ref{sec:s_impl} gives the
implementation details needed to reproduce the experiments.
Section~\ref{sec:s_results} gives the complete results of Experiments~1 to~3.
Section~\ref{sec:s_noise} compares the rendering route with direct curvature
estimation under mesh noise. Numbered items without the prefix S refer to the
main paper.

\section{Derivations}
\label{sec:s_deriv}

Throughout this section, $q$ is a surface point with unit normal $N$, principal
directions $e_1$ and $e_2$, and principal curvatures $\kappa_1$ and $\kappa_2$.
We write $F=\|\dN_q\|_F^2=\kappa_1^2+\kappa_2^2$ and $K=\kappa_1\kappa_2$. As in
the main paper, $\mathbf W=\kappa_1^2e_1e_1^\top+\kappa_2^2e_2e_2^\top$, so that
$\tr\mathbf W=F$. For a viewing direction $\mathbf d$, we write
$x=\langle e_1,\mathbf d\rangle$, $y=\langle e_2,\mathbf d\rangle$, and
$c=\langle N,\mathbf d\rangle$. By Step~1 of the proof of Theorem~1, the
response of a single view is
\begin{equation}
H_{\mathbf d}=\tr(\Pd\mathbf W\Pd)=\tr\mathbf W-\mathbf d^\top\mathbf W\mathbf d
=F-\kappa_1^2x^2-\kappa_2^2y^2 .
\label{eq:s_per_view}
\end{equation}

\subsection{Moments of the visible set}
\label{sec:s_cap}

For directions distributed uniformly on $S^2$, the cosine $c$ to any fixed axis is
uniform on $[-1,1]$. For a point on a convex surface, the visible directions form
the hemisphere $c>0$. On this hemisphere, $c$ is uniform on $[0,1]$, and the
azimuth of $\mathbf d$ about $N$ is uniform. The response~\eqref{eq:s_per_view}
does not change when $\mathbf d$ is replaced by $-\mathbf d$, so its mean over the
hemisphere equals its mean over the sphere (Remark~2).

In the experiments, views with $c<c_0$ are discarded, because finite differences
are unreliable at grazing angles. The visible directions then form the cap
$c\ge c_0$, on which $c$ is uniform on $[c_0,1]$. The azimuth is still uniform,
and $x^2+y^2=1-c^2$, so
\begin{equation}
\mathbb E[c^2]=\frac{1+c_0+c_0^2}{3},\qquad
\mathbb E[x^2]=\mathbb E[y^2]=\frac{1-\mathbb E[c^2]}{2}.
\label{eq:s_cap_moments}
\end{equation}
The mean of~\eqref{eq:s_per_view} over the cap is then
\begin{equation}
\frac{\mathbb E[H_{\mathbf d}]}{F}=1-\frac{1-\mathbb E[c^2]}{2}
=\frac{1+\mathbb E[c^2]}{2}.
\label{eq:s_cap_mean}
\end{equation}
For $c_0=0$, this ratio is $\frac23$. For $c_0=0.1$, it is $0.685$, which is the
predicted constant in Experiments~1 and~2.

\subsection{Expected Harris response}
\label{sec:s_det}

The proof of Proposition~1 uses the second moment of the trace response. We
derive it here for directions distributed uniformly on $S^2$. Write
$A=\kappa_1^2$ and $B=\kappa_2^2$, so that $F=A+B$ and $K^2=AB$. By~(5), the
trace of the structure tensor $\mathbf S_{\mathbf d}$ is the
response~\eqref{eq:s_per_view}, so
\begin{multline}
(\tr\mathbf S_{\mathbf d})^2=(F-Ax^2-By^2)^2=F^2-2F(Ax^2+By^2)\\
+A^2x^4+2ABx^2y^2+B^2y^4 .
\label{eq:s_trace_square}
\end{multline}
The moments in~(12) and~(16) give $\mathbb E[x^2]=\mathbb E[y^2]=\frac13$,
$\mathbb E[x^4]=\mathbb E[y^4]=\frac15$, and $\mathbb E[x^2y^2]=\frac1{15}$.
Hence
\begin{align}
\mathbb E[(\tr\mathbf S_{\mathbf d})^2]&=\frac{F^2}{3}+\frac{3A^2+3B^2+2AB}{15}\notag\\
&=\frac{8F^2-4K^2}{15}.
\label{eq:s_second_moment}
\end{align}
By~(17), $\det\mathbf S_{\mathbf d}=K^2c^2$. The mean of $c^2$ is $\frac13$, so
$\mathbb E[\det\mathbf S_{\mathbf d}]=\frac{K^2}{3}$. The expected Harris
response is then
\begin{equation}
\mathbb E[\det\mathbf S_{\mathbf d}-k(\tr\mathbf S_{\mathbf d})^2]
=\frac{K^2}{3}-\frac{k}{15}\bigl(8F^2-4K^2\bigr),
\end{equation}
which is~(18) after collecting the terms in $K^2$.

\subsection{Variance and relative variance}
\label{sec:s_var}

Proposition~2 and~(20) give the variance and the relative variance of a single
view for directions distributed uniformly on the sphere or on the hemisphere.
Here we derive the relative variance on the cap $c\ge c_0$ of
Section~\ref{sec:s_cap}. On the cap, $x^2=(1-c^2)\cos^2\phi$ and
$y^2=(1-c^2)\sin^2\phi$, where $\phi$ is the azimuth of $\mathbf d$ about $N$,
measured from $e_1$. The azimuth is uniform and independent of $c$. We write
$m=\mathbb E[(1-c^2)^2]$. The averages $\mathbb E[\cos^4\phi]=\frac38$ and
$\mathbb E[\cos^2\phi\sin^2\phi]=\frac18$ give
$\mathbb E[x^4]=\mathbb E[y^4]=\frac{3m}{8}$ and $\mathbb E[x^2y^2]=\frac{m}{8}$.
For $c$ uniform on $[c_0,1]$, $\mathbb E[c^4]=\frac15(1+c_0+c_0^2+c_0^3+c_0^4)$
and $m=1-2\,\mathbb E[c^2]+\mathbb E[c^4]$.

The mean of~\eqref{eq:s_trace_square} with these moments and
with~\eqref{eq:s_cap_moments} is
\begin{equation}
\mathbb E[H_{\mathbf d}^2]=\mathbb E[c^2]\,F^2+\frac{m}{8}\bigl(3F^2-4K^2\bigr).
\label{eq:s_cap_second}
\end{equation}
We write $\gamma=\frac12(1+\mathbb E[c^2])$ for the ratio
in~\eqref{eq:s_cap_mean}, so that $\mathbb E[H_{\mathbf d}]=\gamma F$. The
relative variance is then
\begin{equation}
\frac{\mathrm{Var}[H_{\mathbf d}]}{\mathbb E[H_{\mathbf d}]^2}
=\frac{1}{\gamma^2}\Bigl(\mathbb E[c^2]+\frac{3m}{8}-\frac{m}{2}\,\frac{K^2}{F^2}\Bigr)-1 .
\label{eq:s_cap_relvar}
\end{equation}
The ratio $K^2/F^2$ lies in $[0,\frac14]$, and the relative variance decreases
linearly in it. As on the sphere, the relative variance is therefore largest
where $K=0$ and smallest where $|\kappa_1|=|\kappa_2|$. For $c_0=0$, we have
$\mathbb E[c^2]=\frac13$, $m=\frac8{15}$, and $\gamma=\frac23$,
and~\eqref{eq:s_cap_second} and~\eqref{eq:s_cap_relvar} reduce
to~\eqref{eq:s_second_moment} and~(20). For $c_0=0.1$, we have
$\mathbb E[c^2]=0.37$, $m=0.482$, and $\gamma=0.685$, and the relative variance
lies in $[0.045,0.174]$. The relative standard error of the mean of $L$
independent visible views is then at most $\sqrt{0.174/L}$, which is $10.1\%$
for $L=17$ and below $10\%$ for $L\ge 18$.

\subsection{Surface-length correction}
\label{sec:s_a4}

Let $\mathbf T$ be the $2\times2$ structure tensor of pixel-length gradients at a
pixel, and let $\mathbf n_2$ be the image-plane part of the rendered unit normal
at this pixel, so that $\|\mathbf n_2\|^2=1-c^2$. Under orthographic projection,
a tangent vector $v$ moves the image point by the image-plane part of $v$. We
write $\mathbf M$ for this map from tangent coordinates in the basis
$\{e_1,e_2\}$ to image displacements.
Let the columns of $\mathbf U\in\mathbb R^{3\times2}$ form an orthonormal basis
of the image plane. Then $\mathbf M=\mathbf U^\top[e_1\;e_2]$ and
$\mathbf U^\top N=\mathbf n_2$. The product $[e_1\;e_2][e_1\;e_2]^\top$ is the
projection $I-NN^\top$ onto the tangent plane, so
\begin{equation}
\mathbf M\mathbf M^\top=\mathbf U^\top(I-NN^\top)\mathbf U
=I-\mathbf n_2\mathbf n_2^\top .
\end{equation}
The eigenvalues of this matrix are $1$ and $c^2$, and the eigenvector for $c^2$
is $\mathbf n_2$. Along this direction, the image shortens lengths on the surface
by the factor $c$. By the chain rule, the gradient with respect to tangent
coordinates is $\mathbf M^\top$ times the gradient with respect to image
coordinates. The structure tensor per unit surface length is therefore
$\mathbf M^\top\mathbf T\mathbf M$, and
\begin{gather}
\tr(\mathbf M^\top\mathbf T\mathbf M)=\tr\bigl((I-\mathbf n_2\mathbf n_2^\top)\mathbf T\bigr),\notag\\
\det(\mathbf M^\top\mathbf T\mathbf M)=\det(\mathbf M\mathbf M^\top)\det\mathbf T
=c^2\det\mathbf T .
\end{gather}
These are the two expressions in Remark~4. Without the correction, the squared
gradient along $\mathbf n_2$ is larger by the factor $1/c^2$. Only the cutoff
$c_0$ limits this factor, which is at most $1/c_0^2=100$ for $c_0=0.1$. The row
with pixel-length gradients in Experiment~2 measures the effect of omitting the
correction.

\section{Implementation}
\label{sec:s_impl}

\textit{Renderer.}
We render with PyTorch3D~\cite{ravi2020pytorch3d}. Each view uses an orthographic
camera that looks at the origin from distance $2$. The image covers
$[-0.6,0.6]^2$ in normalized coordinates, and the image size is given with each
experiment in the main paper. The perspective camera of Experiment~2 is at
distance $d$, and its field of view covers $[-0.6,0.6]^2$ at depth $d-0.6$.
Normals are interpolated across each triangle and renormalized. The analytic
surfaces use per-vertex normals, and the ShapeNet models use per-corner crease
normals. The two image-plane channels are differentiated by central differences.
A pixel contributes only if three conditions hold. First, the cosine between its
normal and the viewing direction is at least $c_0=0.1$. Second, both neighbors of
each central difference lie on the object. Third, the depth jump across each
difference is at most $2p(1.5|n_x|/|n_z|+1)$, where $p$ is the pixel size and
$n_x$ is the normal component along the axis of the difference. The normal
predicts a depth change of $2p|n_x|/|n_z|$ across the difference, and the
threshold adds a margin to this value. The third condition therefore rejects
differences across occluding contours.

When an experiment uses a smoothing scale $s$, the normal map is smoothed before
differentiation with a Gaussian of standard deviation $s/p$ pixels. This
smoothing is a normalized convolution~\cite{knutsson1993normconv} over the pixels
of the object, so the background does not enter it. The three conditions are
still evaluated on the unsmoothed normals. The entries of the structure tensor
are averaged over a Gaussian window with a standard deviation of one pixel. This
average is also a normalized convolution, so pixels that fail the conditions do
not contribute. The trace and the determinant are divided by $p^2$ and $p^4$,
which expresses the gradients per unit length in normalized coordinates. They
are then converted to surface length as in Section~\ref{sec:s_a4}. In the
perspective views of Experiment~2, $p$ is the pixel size at the depth of each
pixel. Meshes with more than $20{,}000$ faces use a coarse-rasterization bin
capacity equal to the number of faces, so no face is dropped by bin overflow.

\textit{Aggregation.}
Each pixel that passes the three conditions is back-projected to the three
vertices of its triangle with barycentric weights. In each view, a vertex
receives the weighted mean of the responses of these pixels. A vertex is visible
in a view if at least one such pixel gives it a positive weight. The aggregate is
the mean over the views in which the vertex is visible.

\textit{Analytic surfaces.}
The sphere has radius $0.4$, and the ellipsoid has semi-axes
$(0.45,0.30,0.20)$. The superquadric is $\sum_i|x_i/s_i|^4=1$ with
$s=(0.40,0.32,0.25)$, and the torus has radii $R=0.32$ and $r=0.12$. Each
surface is the zero set of an implicit function $f$. At a point with unit normal
$N=\nabla f/\|\nabla f\|$, the shape operator is
$P\,\nabla^2f\,P/\|\nabla f\|$ up to sign, where $P=I-NN^\top$. The value of $F$
is the squared Frobenius norm of this matrix, and $K$ is the product of its two
eigenvalues in the tangent plane. The reference values therefore do not depend on the mesh.
The meshes of the sphere, the ellipsoid, and the superquadric are icosahedra
subdivided six times, with $81{,}920$ faces. Their vertices are mapped onto the
surface by scaling for the sphere and the ellipsoid and by radial projection for
the superquadric. The torus mesh is a regular grid of $480\times192$ vertices in
the two angle parameters. All vertices lie exactly on the surface.
Experiments~1 to~3 use the analytic normals at the vertices. The noise
experiment uses area-weighted vertex normals of the noisy mesh.

For the noise experiment, we remesh the ellipsoid, the superquadric, and the
torus, so that the vertex density does not correlate with curvature
(Section~\ref{sec:s_noise}). We draw $40{,}000$ points on the mesh by
Poisson-disk sampling~\cite{yuksel2015poisson} in Open3D~\cite{zhou2018open3d}
and project them onto $f=0$ by six Newton steps. Ball
pivoting~\cite{bernardini1999ballpivot} with radii of $1.2$, $1.8$, and $2.6$
times the median nearest-neighbor distance then connects the projected points
into a mesh.

\textit{ShapeNet models.}
We center each ShapeNet~\cite{chang2015shapenet} model at the center of its
bounding box and scale it so that the longest side of the box is $0.9$.
Duplicate vertices are welded. Within each connected component, the faces are
given a consistent orientation, and a visibility vote decides which side is
outside. Per-corner normals use a crease angle of $30^\circ$. Faces of open thin
shells have no global outside, so they are flipped toward each camera. Edges
longer than $0.012$ are bisected by red-green refinement until none remains.
This refinement leaves the geometry unchanged. It places vertices inside large
flat faces, so that vertex noise in Section~\ref{sec:s_noise} reaches flat
regions and Experiment~3 can select points there. On the noisy meshes of
Section~\ref{sec:s_noise}, crease normals are recomputed on the same faces.

Experiment~3 draws $60$ training and $15$ test models from each of the five
categories. These models are disjoint from those of Section~\ref{sec:s_noise}.
We skip six training models that have more than $1.5$ million faces after the
refinement. This leaves $294$ training and $75$ test models.
All models share $256$ viewing directions drawn uniformly at random on the
sphere. Each view is rendered at $512$\,px. The normal map is smoothed before
differentiation with a Gaussian of standard deviation $s=0.02$ in normalized
coordinates. On each model, a coarse pass renders $64$ of these views at
$256$\,px and keeps the vertices that are visible in at least two of them.
Farthest-point sampling then selects $2048$ of these vertices. The normal of a
selected vertex is the normalized mean of the corner normals around it. For each
selected vertex, we store its response in each of the $256$ views and mark the
views in which it is hidden.

\textit{SuperPoint.}
We use the detection head of SuperPoint~\cite{detone2018} with the pretrained
weights released by the authors. For each $8\times8$ cell, the head predicts $65$
logits, one for each pixel of the cell and one for the absence of a keypoint. A
softmax over the $65$ logits gives the score of each pixel. We drop the last bin
and do not apply non-maximum suppression, so the $64$ scores of a cell sum to at
most one. Background pixels are set to zero before the image enters the network.
The gray encoding is the image $\sqrt{1-n_x^2-n_y^2}$ given in the main paper.
The RGB encoding maps the normal $\mathbf n=(n_x,n_y,n_z)$ to $(\mathbf n+1)/2$.
In this encoding, $n_x$ points to the left of the image, $n_y$ points up, and
$n_z$ points toward the camera. These axes are the camera axes of
PyTorch3D with the $z$ axis reversed. The three channels are converted to one gray
channel with the luminance weights $0.2989$, $0.587$, and $0.114$. The scores
are multiplied by the same pixel mask as the trace response. They are
back-projected and averaged in the same way.

\textit{Networks and training.}
Both networks receive the coordinates and the normals of the $2048$ points as six
input channels. The DGCNN regressor follows the part-segmentation configuration
of the original paper~\cite{wang2019dgcnn} without the category input. It uses
$k=20$ neighbors, three EdgeConv blocks of widths $(64,64)$, $(64,64)$, and
$(64)$, and a $1024$-dimensional global feature. Its head has widths $256$,
$256$, and $128$, with dropout $0.5$ after the first two layers. The reduced
DGCNN in Table~\ref{tab:s_e4b_small} has one layer of width $64$ in each EdgeConv
block, a $512$-dimensional global feature, and a head of widths $256$ and $128$
with dropout $0.3$ after the first layer. The PointNet++
regressor follows the segmentation network of the original
paper~\cite{qi2017pointnet2} with single-scale grouping. It has four
set-abstraction layers with $1024$, $256$, $64$, and $16$ centroids and $32$
neighbors each. Four feature-propagation layers interpolate the features back
over three neighbors with inverse-distance weights. The layer widths are those of
the ScanNet~\cite{dai2017scannet} configuration of the original paper. We halve
the ball-query radii of that configuration to $0.05$, $0.1$, $0.2$, and $0.4$,
because our models fit in a box of side $0.9$. The head is a layer of width $128$
with dropout $0.5$, followed by a linear output.

For a set of $L$ views, the target $\rho_L$ of a point is the mean of its
responses over the views of the set in which it is visible. The networks regress
$\log(\rho_L+\epsilon)$, where $\epsilon$ is $10^{-3}$ times the median of
$\rho_L$ over the shape. This logarithm is standardized over the points of each
shape. The loss is the mean squared error over the points with a positive $\rho_L$, so the
points that are hidden in all $L$ views are left out. Both networks are trained
with Adam~\cite{kingma2015adam} at the learning rate $10^{-3}$ and the weight
decay $10^{-4}$. The learning rate follows a cosine
decay~\cite{loshchilov2017sgdr} over $100$ epochs, and the batch size is $16$.
Each time a training shape is loaded, it is rotated about the vertical axis by a
random angle. We train every setting with the seeds $0$, $1$, and $2$. The seed
sets the initialization, the order of the training models, the drawn views, and
the rotations.

\textit{Evaluation.}
We evaluate each network after the last epoch. On each test model, the rank
correlation is computed over the points with a positive reference target, and we
report its mean over the test models. For repeatability, each test shape is
rotated about the vertical axis by a random angle, and Gaussian noise with a
standard deviation of $0.005$ is added to the coordinates. The normals are
rotated with the shape and receive no noise. The rotations and the noise come
from a random generator with a fixed seed, so every network sees the same
perturbed shapes. On the original and on the perturbed shape, we select $64$
keypoints by non-maximum suppression. Points are visited in decreasing order of
the prediction, and a point is kept if it lies farther than $0.03$ from every
kept point. The perturbed shape has the same points as the original, so we
compare the keypoints at the original positions of their points. The
repeatability is the fraction of keypoints of the original shape that have a
keypoint of the perturbed shape within $0.03$, averaged over the test models.

\section{Additional results}
\label{sec:s_results}

\subsection{Experiment 1}
Table~\ref{tab:s_e1} gives the median ratios plotted in Figure~4 of the main
paper. For each number of views and each resolution in that figure, it also gives
the 5--95\% range of the ratio over vertices and the rank correlation with
curvedness.

\begin{table}[!htbp]
\centering
\caption{Experiment~1: median ratio to $\kappa_1^2+\kappa_2^2$ for different view counts and resolutions}
\label{tab:s_e1}
\small
\setlength{\tabcolsep}{4pt}
\begin{threeparttable}
\begin{tabular}{lrrccc}
\toprule
Surface & $L$ & Res. & Ratio & 5--95\% & $\spearman$ \\
\midrule
Sphere & 25 & 512 & 0.687 & [0.662, 0.711] & -- \\
Sphere & 50 & 512 & 0.682 & [0.673, 0.699] & -- \\
Sphere & 100 & 512 & 0.685 & [0.677, 0.693] & -- \\
Sphere & 200 & 512 & 0.685 & [0.679, 0.689] & -- \\
Sphere & 400 & 512 & 0.684 & [0.682, 0.687] & -- \\
Sphere & 200 & 128 & 0.741 & [0.727, 0.756] & -- \\
Sphere & 200 & 256 & 0.698 & [0.691, 0.706] & -- \\
Sphere & 200 & 1024 & 0.683 & [0.679, 0.687] & -- \\
Ellipsoid & 25 & 512 & 0.697 & [0.661, 0.736] & 0.999 \\
Ellipsoid & 50 & 512 & 0.696 & [0.673, 0.725] & 1.000 \\
Ellipsoid & 100 & 512 & 0.695 & [0.680, 0.716] & 1.000 \\
Ellipsoid & 200 & 512 & 0.696 & [0.684, 0.711] & 1.000 \\
Ellipsoid & 400 & 512 & 0.696 & [0.685, 0.708] & 1.000 \\
Ellipsoid & 200 & 128 & 0.774 & [0.740, 0.814] & 0.999 \\
Ellipsoid & 200 & 256 & 0.722 & [0.703, 0.747] & 1.000 \\
Ellipsoid & 200 & 1024 & 0.685 & [0.677, 0.694] & 1.000 \\
Superquadric & 25 & 512 & 0.702 & [0.659, 0.741] & 1.000 \\
Superquadric & 50 & 512 & 0.698 & [0.677, 0.728] & 1.000 \\
Superquadric & 100 & 512 & 0.698 & [0.684, 0.719] & 1.000 \\
Superquadric & 200 & 512 & 0.698 & [0.687, 0.715] & 1.000 \\
Superquadric & 400 & 512 & 0.698 & [0.690, 0.712] & 1.000 \\
Superquadric & 200 & 128 & 0.788 & [0.734, 0.918] & 1.000 \\
Superquadric & 200 & 256 & 0.725 & [0.707, 0.761] & 1.000 \\
Superquadric & 200 & 1024 & 0.687 & [0.676, 0.699] & 1.000 \\
Torus & 25 & 512 & 0.711 & [0.641, 0.770] & 0.798 \\
Torus & 50 & 512 & 0.709 & [0.649, 0.758] & 0.871 \\
Torus & 100 & 512 & 0.709 & [0.650, 0.753] & 0.915 \\
Torus & 200 & 512 & 0.709 & [0.651, 0.751] & 0.935 \\
Torus & 400 & 512 & 0.708 & [0.651, 0.751] & 0.945 \\
Torus & 200 & 128 & 0.792 & [0.712, 0.861] & 0.782 \\
Torus & 200 & 256 & 0.745 & [0.698, 0.795] & 0.894 \\
Torus & 200 & 1024 & 0.690 & [0.631, 0.733] & 0.932 \\
\bottomrule
\end{tabular}
\begin{tablenotes}[para,flushleft]\footnotesize
\item[]\hspace{-\labelsep}For each surface, the first five rows vary the number of views $L$ at $512$\,px, and the last three rows vary the resolution at $L=200$. Res.\ is the image size in pixels per side. The predicted ratio is $0.685$. The ratio and its 5--95\% range over vertices leave out the flattest $10\%$ of the vertices. The rank correlation with $\kappa_1^2+\kappa_2^2$ is undefined on the sphere, where curvedness is constant.
\end{tablenotes}
\end{threeparttable}
\end{table}

\subsection{Experiment 2}
Table~\ref{tab:s_e2} gives every setting of Table~II on each surface. It adds the
ratio to the uniform-view constant, the range of the ratio to the prediction over
vertices, and a perspective run that converts pixel lengths with the depth of the
object center. Table~\ref{tab:s_persp} extends the perspective setting to five
camera distances on the two convex surfaces. Table~\ref{tab:s_sp} compares the
gray and the RGB encodings of the normal map for SuperPoint.

\begin{figure}[h]
\centering
\includegraphics[width=0.9\linewidth]{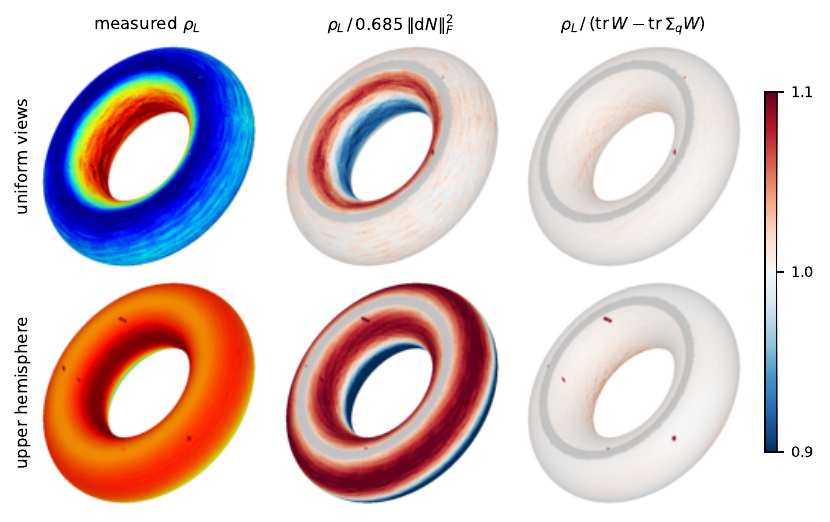}
\caption{Torus with uniform views (top) and with views from the upper hemisphere
only (bottom). Left: measured aggregate, with its own color scale in each row.
Middle: ratio to the uniform-view constant. Right: ratio to the per-vertex
prediction $\tr\mathbf W-\tr(\Sigma_q\mathbf W)$ of Corollary~1. Here $\Sigma_q$
is the second moment of the views in which the vertex is visible. In the two
ratio columns, the flattest $10\%$ of the vertices are gray.}
\label{fig:s_e2_torus}
\end{figure}

Figure~\ref{fig:s_e2_torus} shows the two ratios of Table~\ref{tab:s_e2} vertex
by vertex on the torus. With uniform views, self-occlusion makes the ratio to the
uniform-view constant fall below one on the inner wall and rise above one on the
band just outside it. With views from the upper hemisphere only, this ratio
varies more strongly over the surface. In both cases, the ratio to the prediction
of Corollary~1 is close to one everywhere. A few isolated vertices next to
occluding contours remain as outliers.

\begin{table}[!htbp]
\centering
\caption{Experiment~2: all settings on the three surfaces}
\label{tab:s_e2}
\scriptsize
\setlength{\tabcolsep}{4pt}
\begin{threeparttable}
\begin{tabular}{lcccc}
\toprule
Setting & Const. & Pred. & 5--95\% & $\spearman$ \\
\midrule
\multicolumn{5}{l}{\textit{Ellipsoid}} \\
Ideal & 1.000 & 1.001 & [0.999, 1.003] & 1.000 \\
Perspective, $d=3$ & 1.123 & 1.090 & [1.055, 1.117] & 1.000 \\
Perspective, $d=1.5$ & 1.292 & 1.194 & [1.121, 1.294] & 1.000 \\
\quad center scale & 0.975 & 0.904 & [0.847, 0.930] & 1.000 \\
Upper hemisphere & 1.002 & 1.001 & [0.998, 1.006] & 0.981 \\
Three rings & 1.047 & 1.001 & [0.999, 1.003] & 0.999 \\
One ring at $30^\circ$ & 1.021 & 1.001 & [0.994, 1.017] & 0.925 \\
Pixel-length gradients & 2.001 & 2.002 & [1.551, 2.479] & 0.990 \\
Area-weighted views & 1.100 & 1.101 & [1.088, 1.112] & 1.000 \\
Three channels & 1.467 & 1.469 & [1.452, 1.485] & 1.000 \\
Determinant & -- & 1.003 & [1.001, 1.005] & 0.961 \\
Harris, $k=0.04$ & -- & -- & -- & 0.359 \\
\midrule
\multicolumn{5}{l}{\textit{Superquadric}} \\
Ideal & 1.003 & 1.006 & [0.996, 1.019] & 1.000 \\
Perspective, $d=3$ & 1.160 & 1.122 & [1.071, 1.176] & 1.000 \\
Perspective, $d=1.5$ & 1.376 & 1.244 & [1.154, 1.335] & 1.000 \\
\quad center scale & 0.985 & 0.895 & [0.803, 0.961] & 1.000 \\
Upper hemisphere & 1.007 & 1.006 & [0.995, 1.034] & 0.985 \\
Three rings & 0.949 & 1.006 & [0.995, 1.019] & 0.998 \\
One ring at $30^\circ$ & 0.960 & 1.006 & [0.991, 1.027] & 0.955 \\
Pixel-length gradients & 2.576 & 2.581 & [1.529, 3.325] & 0.986 \\
Area-weighted views & 1.104 & 1.108 & [1.094, 1.123] & 1.000 \\
Three channels & 1.473 & 1.478 & [1.459, 1.502] & 1.000 \\
Determinant & -- & 1.030 & [1.004, 3.969] & 0.827 \\
Harris, $k=0.04$ & -- & -- & -- & $-0.208$ \\
\midrule
\multicolumn{5}{l}{\textit{Torus}} \\
Ideal & 1.007 & 1.003 & [1.000, 1.013] & 0.933 \\
Perspective, $d=3$ & 1.088 & 1.045 & [0.899, 1.156] & 0.025 \\
Perspective, $d=1.5$ & 1.140 & 1.088 & [0.833, 1.346] & $-0.425$ \\
\quad center scale & 1.009 & 0.973 & [0.836, 1.048] & 0.395 \\
Upper hemisphere & 1.005 & 1.004 & [0.999, 1.051] & 0.391 \\
Three rings & 1.060 & 1.004 & [0.999, 1.012] & 0.938 \\
One ring at $30^\circ$ & 1.045 & 1.004 & [0.997, 1.052] & 0.430 \\
Pixel-length gradients & 2.747 & 2.682 & [2.140, 5.692] & 0.444 \\
Area-weighted views & 1.103 & 1.101 & [1.069, 1.139] & 0.972 \\
Three channels & 1.474 & 1.468 & [1.377, 1.634] & 0.992 \\
Determinant & -- & 1.012 & [1.004, 1.054] & 0.997 \\
Harris, $k=0.04$ & -- & -- & -- & 0.998 \\
\bottomrule
\end{tabular}
\begin{tablenotes}[para,flushleft]\scriptsize
\item[]\hspace{-\labelsep}The rows follow Table~II, and every setting uses $L=198$ views at $1024$\,px. Only vertices visible in at least three views enter the statistics. Const.\ is the median ratio to the uniform-view value $0.685\,(\kappa_1^2+\kappa_2^2)$. Pred.\ is the median ratio to the prediction of Corollary~1, and 5--95\% is its range over vertices. These ratios leave out the flattest $10\%$ of the vertices. For the determinant, the prediction is $K^2N^\top\Sigma_qN$, and the ratio leaves out the $10\%$ of the vertices with the smallest $K^2$. The determinant has no Const.\ entry because its prediction depends on $K$. The Harris response has no ratios because it changes sign. $\spearman$ is the rank correlation with $\kappa_1^2+\kappa_2^2$. The rank correlation with $K^2$ is 1.000, 0.987, 0.997 for the determinant and 0.552, 0.265, 0.998 for the Harris response on the three surfaces. The aggregate of the Harris response is negative at 16.7\%, 59.7\%, 55.6\% of the vertices. The perspective rows convert pixel lengths to world lengths with the depth of each pixel. The row center scale uses the depth of the object center for every pixel instead.
\end{tablenotes}
\end{threeparttable}
\end{table}

\begin{table}[!htbp]
\centering
\caption{Experiment~2: perspective projection at different camera distances}
\label{tab:s_persp}
\small
\setlength{\tabcolsep}{4pt}
\begin{threeparttable}
\begin{tabular}{ccccc}
\toprule
& \multicolumn{2}{c}{Ellipsoid} & \multicolumn{2}{c}{Superquadric} \\
\cmidrule(lr){2-3}\cmidrule(lr){4-5}
$d$ & Ratio & $(\text{ratio}-1)\,d$ & Ratio & $(\text{ratio}-1)\,d$ \\
\midrule
1.5 & 1.194 & 0.291 & 1.244 & 0.367 \\
3 & 1.090 & 0.269 & 1.122 & 0.366 \\
6 & 1.040 & 0.242 & 1.064 & 0.386 \\
12 & 1.019 & 0.230 & 1.032 & 0.381 \\
24 & 1.009 & 0.227 & 1.018 & 0.422 \\
\bottomrule
\end{tabular}
\begin{tablenotes}[para,flushleft]\footnotesize
\item[]\hspace{-\labelsep}$L=198$ views at $1024$\,px. Ratio is the median ratio to the prediction of Corollary~1 without the flattest $10\%$ of the vertices. The excess multiplied by the camera distance $d$ stays roughly constant, so the excess decays roughly as $1/d$.
\end{tablenotes}
\end{threeparttable}
\end{table}

\begin{table}[!htbp]
\centering
\caption{Experiment~2: SuperPoint on two encodings of the normal map}
\label{tab:s_sp}
\small
\setlength{\tabcolsep}{3.5pt}
\begin{threeparttable}
\begin{tabular}{lcccccc}
\toprule
& \multicolumn{3}{c}{$\spearman$} & \multicolumn{3}{c}{$\spearman(K^2)$} \\
\cmidrule(lr){2-4}\cmidrule(lr){5-7}
Surface & Trace & Gray & RGB & Trace & Gray & RGB \\
\midrule
Ellipsoid & 1.000 & 0.773 & 0.498 & 0.960 & 0.816 & 0.550 \\
Superquadric & 1.000 & 0.869 & 0.807 & 0.765 & 0.826 & 0.731 \\
Torus & 0.915 & 0.342 & 0.424 & 0.915 & 0.342 & 0.424 \\
\bottomrule
\end{tabular}
\begin{tablenotes}[para,flushleft]\footnotesize
\item[]\hspace{-\labelsep}$L=100$ views at $512$\,px. SuperPoint uses the same views and pixel masks as the trace response. Gray and RGB are the two encodings of the normal map. The gray encoding is $\sqrt{1-n_x^2-n_y^2}$, and the RGB encoding is given in Section~\ref{sec:s_impl}. $\spearman$ and $\spearman(K^2)$ are the rank correlations with $\kappa_1^2+\kappa_2^2$ and with $K^2$.
\end{tablenotes}
\end{threeparttable}
\end{table}

\subsection{Experiment 3}
Table~\ref{tab:s_e4a} gives the view budget on the analytic surfaces for four
budgets. Table~\ref{tab:s_e4a_sn} gives the single-view relative variance on
ShapeNet for each category and for three subsets of the points.
Table~\ref{tab:s_e4b_small} repeats the training experiment with a reduced DGCNN.
The reduced network shows the same pattern as Table~IV. With $L=4$ and $L=8$,
redrawn views give a higher mean rank correlation than a fixed draw.

\begin{table}[!htbp]
\centering
\caption{Experiment~3: view budget on the analytic surfaces}
\label{tab:s_e4a}
\small
\setlength{\tabcolsep}{3pt}
\begin{threeparttable}
\begin{tabular}{lcccccc}
\toprule
Surface & Var.\ ratio & Rel.\ var. & $L=5$ & $10$ & $17$ & $35$ \\
\midrule
Ellipsoid & 0.996 & 0.105 & 0.955 & 0.460 & 0.014 & 0.000 \\
Superquadric & 0.999 & 0.135 & 0.930 & 0.654 & 0.099 & 0.005 \\
Torus & 0.986 & 0.120 & 0.992 & 0.591 & 0.028 & 0.000 \\
\bottomrule
\end{tabular}
\begin{tablenotes}[para,flushleft]\footnotesize
\item[]\hspace{-\labelsep}Each surface has $400$ random views and $3000$ random vertices. Var.\ ratio is the median ratio between the measured and the predicted single-view variance. Its 5--95\% ranges over vertices are [0.983, 1.011], [0.964, 1.035], and [0.951, 1.009] on the three surfaces. Rel.\ var.\ is the median single-view relative variance, and its bound is $0.174$. These two columns use the vertices with at least $20$ visible views. The last four columns give the fraction of vertices whose root-mean-square relative error over $50$ draws of $L$ visible views exceeds $10\%$. A vertex enters a column only if it has at least $2L$ visible views. The column $L=17$ is the column $>10\%$ of Table~III.
\end{tablenotes}
\end{threeparttable}
\end{table}

\begin{table}[!htbp]
\centering
\caption{Experiment~3: single-view relative variance on ShapeNet}
\label{tab:s_e4a_sn}
\small
\setlength{\tabcolsep}{3pt}
\begin{threeparttable}
\begin{tabular}{lcccccc}
\toprule
Category & Models & All & Top 50\% & Top 25\% & $>10\%$ & Visible \\
\midrule
Airplane & 75 & 0.671 & 0.452 & 0.412 & 0.888 & 85 \\
Car & 74 & 0.680 & 0.504 & 0.468 & 0.897 & 96 \\
Lamp & 75 & 0.995 & 0.750 & 0.696 & 0.841 & 88 \\
Chair & 74 & 1.746 & 0.795 & 0.593 & 0.929 & 87 \\
Table & 71 & 3.432 & 0.982 & 0.592 & 0.929 & 89 \\
\bottomrule
\end{tabular}
\begin{tablenotes}[para,flushleft]\footnotesize
\item[]\hspace{-\labelsep}Models is the number of models in the category. All, Top 50\%, and Top 25\% are the median single-view relative variances over all points, over the half of the points with the larger mean response, and over the quarter with the largest mean response. Each value is the median over the models of the median over the points. Flat points raise the value over all points, because their mean response is close to zero. The column Top 50\% is the column Rel.\ var.\ of Table~III, and dividing it by $0.01$ gives the column Views of Table~III. The column $>10\%$ pools the points in the Top 50\% subset of all models in the category and gives the fraction whose root-mean-square relative error over $50$ draws of $17$ visible views exceeds $10\%$, as in Table~\ref{tab:s_e4a}. A point enters this column only if it has at least $34$ visible views. Visible is the median number of visible views out of $256$. Only points with at least $20$ visible views enter the statistics.
\end{tablenotes}
\end{threeparttable}
\end{table}

\begin{table}[!htbp]
\centering
\caption{Experiment~3 with a reduced DGCNN}
\label{tab:s_e4b_small}
\small
\setlength{\tabcolsep}{4pt}
\begin{threeparttable}
\begin{tabular}{llcc}
\toprule
Target & $L$ & $\spearman$ & Rep. \\
\midrule
All views & 256 & $0.708 \pm 0.004$ & $0.702 \pm 0.003$ \\
Fixed & 32 & $0.701 \pm 0.002$ & $0.709 \pm 0.002$ \\
Fixed & 16 & $0.694 \pm 0.000$ & $0.706 \pm 0.007$ \\
Redrawn & 16 & $\mathbf{0.698} \pm 0.004$ & $\mathbf{0.711} \pm 0.005$ \\
Fixed & 8 & $0.684 \pm 0.004$ & $0.705 \pm 0.009$ \\
Redrawn & 8 & $\mathbf{0.690} \pm 0.005$ & $\mathbf{0.719} \pm 0.005$ \\
Fixed & 4 & $0.674 \pm 0.000$ & $0.675 \pm 0.006$ \\
Redrawn & 4 & $\mathbf{0.682} \pm 0.005$ & $\mathbf{0.730} \pm 0.006$ \\
\bottomrule
\end{tabular}
\begin{tablenotes}[para,flushleft]\footnotesize
\item[]\hspace{-\labelsep}Mean $\pm$ standard deviation over three seeds on the $75$ test models. Section~\ref{sec:s_impl} describes the reduced network, and the columns are as in Table~IV. At each $L$, a mean of Redrawn is in bold when it is higher than that of Fixed.
\end{tablenotes}
\end{threeparttable}
\end{table}

\section{Comparison with direct curvature estimation}
\label{sec:s_noise}

\subsection{Noise and scale}
The trace averages squared derivatives. On a mesh with edge length $h$, vertex
noise of standard deviation $\sigma$ perturbs the interpolated normals by roughly
$\sigma/h$ and their derivatives by roughly $\sigma/h^2$. The squared derivatives
then contain a positive noise term in every view. Smoothing the structure tensor
averages this term but cannot remove it. The normal map therefore has to be
smoothed with a Gaussian of standard deviation $s$ before it is differentiated,
and the aggregate then estimates curvedness at the scale $s$. A larger scale
suppresses more noise and resolves less detail. Direct estimators face the same
trade-off through the size of their neighborhood. The analysis therefore predicts
no advantage for the rendering route under noise, and this section compares the
two routes at matched scales.

\subsection{Protocol}
\begin{figure}[h]
\centering
\includegraphics[width=\linewidth]{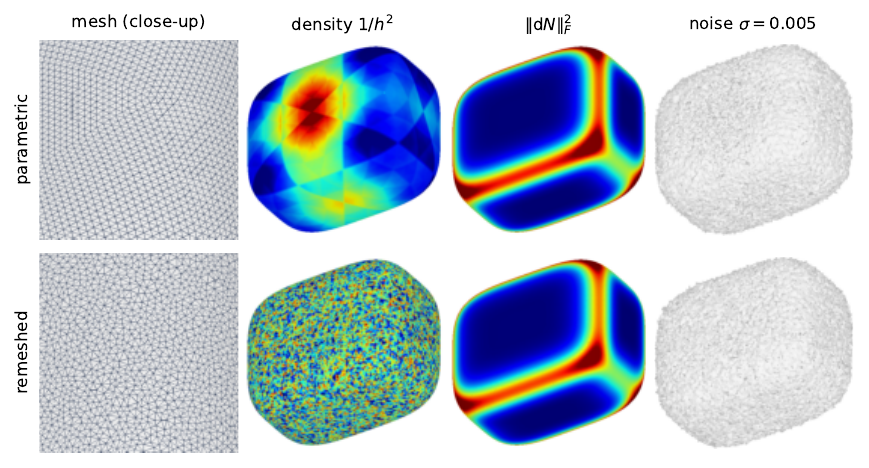}
\caption{Superquadric meshes for the noise experiment, parametric (top) and
remeshed (bottom). The noise level $\sigma$ is a fraction of the bounding-box
diagonal, and the density is shown on a log scale with its own color scale in
each row. On the parametric mesh, the vertex density is highest at
the centers of the flat faces, where the curvature is lowest. Vertex noise
therefore disturbs the flat regions most, and every estimator ranks them as
curved. Poisson-disk remeshing removes this structure.}
\label{fig:s_e3_meshes}
\end{figure}

A fair comparison needs two precautions. First, the reference must not come from
an estimator under test, so we use the analytic curvedness of the clean surface at
each vertex. Second, the mesh sampling must not correlate with curvature. Noise
affects every estimator roughly in proportion to $1/h^2$. A mesh that is denser in
curved regions therefore inflates the rank correlation of every estimator, and a mesh that is
denser in flat regions makes every estimator rank flat regions as curved. On the
parametric meshes of Experiment~1, the sign of every rank correlation under noise
follows the sign of the correlation between $1/h^2$ and curvedness
(Table~\ref{tab:s_e3_mesh}). We therefore remesh the ellipsoid, the superquadric,
and the torus as described in Section~\ref{sec:s_impl}. After remeshing, the
vertex density no longer correlates with curvedness (Figure~\ref{fig:s_e3_meshes}
and Table~\ref{tab:s_e3_mesh}).

The cotangent estimator~\cite{meyer2003} computes the mean curvature normal with
cotangent weights and the Gaussian curvature by the angle deficit. Both are
divided by the mixed Voronoi area, and the estimator returns $4H^2-2K$, which
equals $\kappa_1^2+\kappa_2^2$. Jet fitting~\cite{cazals2005} fits a quadratic
height function by weighted least squares in a local frame given by principal
component analysis. Each neighbor is weighted by a Gaussian of its distance in the
tangent plane, and the estimator returns $\kappa_1^2+\kappa_2^2$ of the fitted
surface. The neighborhood of a vertex is its two-ring, its $96$ nearest vertices
within the six-ring, or all vertices within a radius $r$. The two-ring has about
$18$ vertices on these meshes, and a radius neighborhood is subsampled to at most
$400$ vertices.

We add Gaussian noise to the vertices with a standard deviation $\sigma$ of
$0.002$, $0.005$, or $0.01$ times the bounding-box diagonal. The scale sweep in
Table~\ref{tab:s_e3b} uses three seeds per level and $100$ views at $512$\,px. The comparison without
smoothing in Table~\ref{tab:s_e3_mesh} uses five seeds and $200$ views. The
rendering estimate uses area-weighted vertex normals of the noisy mesh. It smooths
the normal map before differentiation with a Gaussian of standard deviation
$s\in\{0,0.005,0.01,0.02,0.04\}$. Jet fitting uses the radii
$r\in\{0.01,0.02,0.04,0.08\}$. Without smoothing, the rendering estimate, the
cotangent estimator, and jet fitting on the two-ring all lose the ranking at the
lowest noise level (Table~\ref{tab:s_e3_mesh}). The cotangent estimator has no
scale parameter, so we compare the rendering route with jet fitting, each at its
best scale.

\begin{table}[!htbp]
\centering
\caption{Noise experiment without smoothing on parametric and remeshed meshes}
\label{tab:s_e3_mesh}
\scriptsize
\setlength{\tabcolsep}{2pt}
\begin{threeparttable}
\begin{tabular}{lccc}
\toprule
Method & $\sigma=0.002$ & $0.005$ & $0.01$ \\
\midrule
\multicolumn{4}{l}{\textit{Ellipsoid, parametric}, $\spearman(h^{-2})=0.762$} \\
Rendering, no smoothing & $0.575 \pm 0.007$ & $0.451 \pm 0.003$ & $0.160 \pm 0.006$ \\
Cotangent & $0.313 \pm 0.006$ & $0.070 \pm 0.002$ & $0.017 \pm 0.002$ \\
Jet, two-ring & $0.298 \pm 0.001$ & $0.112 \pm 0.002$ & $0.024 \pm 0.003$ \\
\midrule
\multicolumn{4}{l}{\textit{Superquadric, parametric}, $\spearman(h^{-2})=-0.676$} \\
Rendering, no smoothing & $-0.508 \pm 0.014$ & $-0.471 \pm 0.010$ & $-0.262 \pm 0.008$ \\
Cotangent & $-0.364 \pm 0.002$ & $-0.115 \pm 0.003$ & $-0.029 \pm 0.003$ \\
Jet, two-ring & $-0.317 \pm 0.007$ & $-0.187 \pm 0.004$ & $-0.041 \pm 0.004$ \\
\midrule
\multicolumn{4}{l}{\textit{Torus, parametric}, $\spearman(h^{-2})=0.438$} \\
Rendering, no smoothing & $0.400 \pm 0.004$ & $0.179 \pm 0.010$ & $0.036 \pm 0.004$ \\
Cotangent & $0.114 \pm 0.002$ & $0.019 \pm 0.003$ & $0.004 \pm 0.003$ \\
Jet, two-ring & $0.153 \pm 0.005$ & $0.035 \pm 0.004$ & $0.009 \pm 0.007$ \\
\midrule
\multicolumn{4}{l}{\textit{Ellipsoid, remeshed}, $\spearman(h^{-2})=0.002$} \\
Rendering, no smoothing & $0.008 \pm 0.019$ & $0.000 \pm 0.015$ & $-0.013 \pm 0.004$ \\
Cotangent & $0.005 \pm 0.004$ & $-0.002 \pm 0.003$ & $-0.003 \pm 0.004$ \\
Jet, two-ring & $0.005 \pm 0.008$ & $0.001 \pm 0.008$ & $-0.000 \pm 0.004$ \\
Jet, 96 neighbors & $0.628 \pm 0.003$ & $0.130 \pm 0.013$ & $0.010 \pm 0.016$ \\
\midrule
\multicolumn{4}{l}{\textit{Superquadric, remeshed}, $\spearman(h^{-2})=0.006$} \\
Rendering, no smoothing & $0.011 \pm 0.014$ & $-0.006 \pm 0.020$ & $-0.010 \pm 0.015$ \\
Cotangent & $-0.001 \pm 0.004$ & $0.001 \pm 0.004$ & $0.000 \pm 0.003$ \\
Jet, two-ring & $0.025 \pm 0.005$ & $-0.001 \pm 0.007$ & $-0.003 \pm 0.007$ \\
Jet, 96 neighbors & $0.865 \pm 0.002$ & $0.360 \pm 0.006$ & $0.037 \pm 0.011$ \\
\midrule
\multicolumn{4}{l}{\textit{Torus, remeshed}, $\spearman(h^{-2})=-0.005$} \\
Rendering, no smoothing & $-0.012 \pm 0.016$ & $-0.007 \pm 0.015$ & $-0.006 \pm 0.015$ \\
Cotangent & $-0.002 \pm 0.005$ & $0.001 \pm 0.005$ & $-0.001 \pm 0.005$ \\
Jet, two-ring & $-0.004 \pm 0.006$ & $0.000 \pm 0.005$ & $-0.002 \pm 0.005$ \\
Jet, 96 neighbors & $0.159 \pm 0.004$ & $0.071 \pm 0.012$ & $0.013 \pm 0.010$ \\
\bottomrule
\end{tabular}
\begin{tablenotes}[para,flushleft]\scriptsize
\item[]\hspace{-\labelsep}Rank correlation with the analytic curvedness under vertex noise, mean $\pm$ standard deviation over five seeds. The noise level $\sigma$ is a fraction of the bounding-box diagonal. The rendering estimate uses $200$ views at $512$\,px and no smoothing. Jet fitting uses either the two-ring of each vertex or the $96$ nearest vertices within its six-ring. Each group row gives the rank correlation $\spearman(h^{-2})$ between the vertex density $1/h^2$ and curvedness, where $h$ is the mean length of the edges at a vertex.
\end{tablenotes}
\end{threeparttable}
\end{table}

\begin{table}[!htbp]
\centering
\caption{Noise experiment: full scale sweep on the remeshed surfaces}
\label{tab:s_e3b}
\scriptsize
\setlength{\tabcolsep}{3.5pt}
\begin{threeparttable}
\begin{tabular}{lcrrrr}
\toprule
Method & Scale & $\sigma=0$ & $0.002$ & $0.005$ & $0.01$ \\
\midrule
\multicolumn{6}{l}{\textit{Ellipsoid}} \\
Rendering, $s$ & 0 & 0.996 & 0.001 & 0.002 & $-0.014$ \\
Rendering, $s$ & 0.005 & 0.999 & 0.164 & 0.002 & 0.004 \\
Rendering, $s$ & 0.01 & 1.000 & 0.788 & 0.231 & 0.028 \\
Rendering, $s$ & 0.02 & 0.999 & 0.986 & 0.842 & 0.131 \\
Rendering, $s$ & 0.04 & 0.998 & 0.996 & 0.974 & 0.584 \\
Jet, $r$ & 0.01 & 1.000 & $-0.001$ & $-0.002$ & $-0.004$ \\
Jet, $r$ & 0.02 & 1.000 & 0.096 & 0.000 & $-0.001$ \\
Jet, $r$ & 0.04 & 1.000 & 0.870 & 0.425 & 0.032 \\
Jet, $r$ & 0.08 & 1.000 & 0.996 & 0.976 & 0.806 \\
\midrule
\multicolumn{6}{l}{\textit{Superquadric}} \\
Rendering, $s$ & 0 & 0.997 & 0.020 & 0.006 & $-0.006$ \\
Rendering, $s$ & 0.005 & 0.998 & 0.222 & 0.036 & 0.014 \\
Rendering, $s$ & 0.01 & 1.000 & 0.851 & 0.324 & 0.046 \\
Rendering, $s$ & 0.02 & 0.999 & 0.992 & 0.928 & 0.265 \\
Rendering, $s$ & 0.04 & 0.995 & 0.994 & 0.985 & 0.851 \\
Jet, $r$ & 0.01 & 0.999 & 0.002 & $-0.003$ & $-0.005$ \\
Jet, $r$ & 0.02 & 1.000 & 0.078 & $-0.003$ & $-0.001$ \\
Jet, $r$ & 0.04 & 1.000 & 0.902 & 0.428 & 0.037 \\
Jet, $r$ & 0.08 & 0.999 & 0.997 & 0.982 & 0.858 \\
\midrule
\multicolumn{6}{l}{\textit{Torus}} \\
Rendering, $s$ & 0 & 0.536 & $-0.022$ & $-0.011$ & $-0.007$ \\
Rendering, $s$ & 0.005 & 0.376 & 0.156 & 0.009 & $-0.012$ \\
Rendering, $s$ & 0.01 & 0.339 & 0.243 & 0.127 & 0.002 \\
Rendering, $s$ & 0.02 & 0.325 & 0.274 & 0.242 & 0.051 \\
Rendering, $s$ & 0.04 & 0.412 & 0.371 & 0.367 & 0.133 \\
Jet, $r$ & 0.01 & 0.967 & $-0.010$ & 0.003 & 0.005 \\
Jet, $r$ & 0.02 & 0.993 & 0.021 & $-0.003$ & 0.002 \\
Jet, $r$ & 0.04 & 0.994 & 0.234 & 0.104 & 0.015 \\
Jet, $r$ & 0.08 & 0.979 & 0.754 & 0.491 & 0.259 \\
\bottomrule
\end{tabular}
\begin{tablenotes}[para,flushleft]\scriptsize
\item[]\hspace{-\labelsep}Rank correlation with the analytic curvedness, mean over three seeds. The rendering estimate uses $100$ views at $512$\,px and smooths the normal map before differentiation with a Gaussian of standard deviation $s$. Jet fitting uses all vertices within the radius $r$, subsampled to at most $400$. For each $\sigma$, Table~\ref{tab:noise_robustness} takes the best scale of each method.
\end{tablenotes}
\end{threeparttable}
\end{table}

\subsection{Results}
On the ellipsoid and the superquadric, both routes reach nearly the same rank
correlation at the two lower noise levels (Table~\ref{tab:noise_robustness}). At
the highest level, jet fitting reaches $0.806$ on the ellipsoid and the rendering
route reaches $0.584$, while the two routes stay close on the superquadric. On the
torus, jet fitting is better at every noise level and also without noise. Without
noise, the rendering estimate on the remeshed torus reaches only $0.536$. With
analytic normals on the parametric torus, it reaches $0.935$ in Experiment~1. This
suggests that the normals of the irregular mesh carry errors that reorder the
vertices of the torus, where curvedness varies only by a factor of $1.36$.

ShapeNet models have no curvature reference. On them we therefore measure
stability, which is the rank correlation between an estimate on a noisy mesh and
the same estimate on the clean mesh. We draw six models at random from each of
the five categories of Experiment~3 and preprocess them as in
Section~\ref{sec:s_impl}. These $30$ models are disjoint from the $369$ models of
Experiment~3. We pair each rendering scale with the jet radius that agrees with
it best on the clean meshes. The agreement of these pairs lies between $0.353$ and
$0.515$ (Table~\ref{tab:noise_shapenet}). This suggests that creases and thin
shells make the two routes measure different quantities. Averaged over the $30$
models, jet fitting is more stable than the rendering route in every cell of
Table~\ref{tab:noise_shapenet} but one. The exception is the smallest scale at
the highest noise level, where both stabilities are close to zero. The gap is
small at the smallest scale and larger at the two larger scales.

The average hides a dependence on the geometry (Table~\ref{tab:s_e3c}). Tables
are almost entirely planar with sharp creases, and their curved-area fraction is
$0.01$. On them, the two routes are close at the small and medium scales.
Airplanes are mostly smoothly curved, with a curved-area fraction of $0.60$, and
on them the advantage of jet fitting is the largest. This suggests that a
quadric fit across a crease is a poor local model, whereas the crease normals of
the renderer represent the crease as a jump.

Robustness under noise is therefore set by the estimation scale, and at matched
scales the rendering route offers no advantage over jet fitting. The value of the
rendering route lies in its exact relation to curvedness, which Experiments~1
and~2 confirm.

\begin{table}[!htbp]
\centering
\caption{Noise experiment: rank correlation with curvedness on the remeshed surfaces}
\label{tab:noise_robustness}
\small
\setlength{\tabcolsep}{3.5pt}
\begin{threeparttable}
\begin{tabular}{llcccc}
\toprule
& & \multicolumn{4}{c}{$\sigma$} \\
\cmidrule(lr){3-6}
Surface & Method & 0 & 0.002 & 0.005 & 0.01 \\
\midrule
Ellipsoid & Rendering & 1.000 & 0.996 & 0.974 & 0.584 \\
 & Jet & 1.000 & 0.996 & 0.976 & 0.806 \\
Superquadric & Rendering & 1.000 & 0.994 & 0.985 & 0.851 \\
 & Jet & 1.000 & 0.997 & 0.982 & 0.858 \\
Torus & Rendering & 0.536 & 0.371 & 0.367 & 0.133 \\
 & Jet & 0.994 & 0.754 & 0.491 & 0.259 \\
\bottomrule
\end{tabular}
\begin{tablenotes}[para,flushleft]\footnotesize
\item[]\hspace{-\labelsep}Mean over three seeds. The noise level $\sigma$ is a fraction of the bounding-box diagonal. Each entry takes the best smoothing scale of its method from Table~\ref{tab:s_e3b}. The smoothing scale is the standard deviation $s$ for rendering and the radius $r$ for jet fitting. For every $\sigma>0$, the best scales are $s=0.04$ and $r=0.08$.
\end{tablenotes}
\end{threeparttable}
\end{table}

\begin{table}[!htbp]
\centering
\caption{Noise experiment: stability on $30$ ShapeNet models}
\label{tab:noise_shapenet}
\footnotesize
\setlength{\tabcolsep}{2.2pt}
\begin{threeparttable}
\begin{tabular}{lcccccc}
\toprule
 & \multicolumn{2}{c}{$s=0.01$, $r=0.02$} & \multicolumn{2}{c}{$s=0.02$, $r=0.04$} & \multicolumn{2}{c}{$s=0.04$, $r=0.08$} \\
\cmidrule(lr){2-3}\cmidrule(lr){4-5}\cmidrule(lr){6-7}
$\sigma$ & Render & Jet & Render & Jet & Render & Jet \\
\midrule
0.002 & 0.564 & 0.668 & 0.603 & 0.774 & 0.643 & 0.795 \\
0.005 & 0.128 & 0.149 & 0.276 & 0.551 & 0.408 & 0.705 \\
0.01 & 0.012 & 0.001 & 0.061 & 0.158 & 0.099 & 0.494 \\
\midrule
Agreement & \multicolumn{2}{c}{0.515} & \multicolumn{2}{c}{0.399} & \multicolumn{2}{c}{0.353} \\
\bottomrule
\end{tabular}
\begin{tablenotes}[para,flushleft]\scriptsize
\item[]\hspace{-\labelsep}Stability is the rank correlation between the estimate on a noisy mesh and the same estimate on the clean mesh, averaged over the $30$ models. Each noise level has one draw per model, and each estimate is evaluated at $4000$ random vertices. The rendering estimate uses $100$ views at $512$\,px. Each rendering scale $s$ is paired with the jet radius $r$ that agrees with it best on the clean meshes. Agreement is the rank correlation between the two estimates of a pair on the clean meshes.
\end{tablenotes}
\end{threeparttable}
\end{table}

\begin{table}[!htbp]
\centering
\caption{Noise experiment: stability on ShapeNet by category}
\label{tab:s_e3c}
\scriptsize
\setlength{\tabcolsep}{2.5pt}
\begin{threeparttable}
\begin{tabular}{llcccccc}
\toprule
& & \multicolumn{2}{c}{$s=0.01$, $r=0.02$} & \multicolumn{2}{c}{$s=0.02$, $r=0.04$} & \multicolumn{2}{c}{$s=0.04$, $r=0.08$} \\
\cmidrule(lr){3-4}\cmidrule(lr){5-6}\cmidrule(lr){7-8}
Category & $\sigma$ & Render & Jet & Render & Jet & Render & Jet \\
\midrule
Airplane & 0.002 & 0.440 & 0.659 & 0.411 & 0.864 & 0.388 & 0.873 \\
 & 0.005 & 0.074 & 0.131 & 0.129 & 0.635 & 0.170 & 0.789 \\
 & 0.01 & 0.032 & $-0.004$ & 0.053 & 0.120 & 0.066 & 0.586 \\
Car & 0.002 & 0.819 & 0.799 & 0.831 & 0.879 & 0.774 & 0.895 \\
 & 0.005 & 0.313 & 0.255 & 0.555 & 0.715 & 0.611 & 0.838 \\
 & 0.01 & 0.068 & $-0.020$ & 0.125 & 0.271 & 0.167 & 0.671 \\
Chair & 0.002 & 0.630 & 0.713 & 0.733 & 0.865 & 0.778 & 0.887 \\
 & 0.005 & 0.082 & 0.051 & 0.258 & 0.597 & 0.499 & 0.790 \\
 & 0.01 & $-0.012$ & $-0.058$ & 0.026 & 0.138 & 0.077 & 0.506 \\
Lamp & 0.002 & 0.325 & 0.621 & 0.373 & 0.644 & 0.568 & 0.565 \\
 & 0.005 & 0.001 & 0.159 & 0.074 & 0.426 & 0.286 & 0.434 \\
 & 0.01 & $-0.033$ & 0.044 & 0.014 & 0.153 & $-0.003$ & 0.227 \\
Table & 0.002 & 0.608 & 0.547 & 0.670 & 0.620 & 0.709 & 0.756 \\
 & 0.005 & 0.169 & 0.147 & 0.362 & 0.380 & 0.473 & 0.677 \\
 & 0.01 & 0.005 & 0.043 & 0.085 & 0.110 & 0.191 & 0.481 \\
\bottomrule
\end{tabular}
\begin{tablenotes}[para,flushleft]\scriptsize
\item[]\hspace{-\labelsep}Mean stability over the six models of each category, with the scale pairs of Table~\ref{tab:noise_shapenet}. The curved-area fraction of a model is the share of its surface area in faces whose corner normals deviate from the face normal by more than about $2.6^\circ$. Its mean is 0.60 for airplanes, 0.46 for cars, 0.28 for chairs, 0.53 for lamps, and 0.01 for tables. The jet advantage of a model is the stability of jet fitting at $r=0.04$ minus that of rendering at $s=0.02$, averaged over $\sigma=0.002$ and $0.005$. Over the $30$ models, the rank correlation of the jet advantage is $+0.27$ with the curved-area fraction, $+0.22$ with the number of connected components, $-0.03$ with the fraction of faces in open components, and $+0.18$ with the number of faces.
\end{tablenotes}
\end{threeparttable}
\end{table}

\FloatBarrier
\bibliographystyle{IEEEtran}
\bibliography{refs}